\documentclass[letterpaper]{article} 
\usepackage{aaai2027}
\usepackage[hyphens]{url}  
\usepackage{graphicx} 
\usepackage{natbib}  
\usepackage{caption} 
\usepackage{algorithm}
\usepackage{algorithmic}
\usepackage{newfloat}
\usepackage{listings}
\DeclareCaptionStyle{ruled}{labelfont=normalfont,labelsep=colon,strut=off} 
\floatstyle{ruled}
\newfloat{listing}{tb}{lst}{}
\floatname{listing}{Listing}
\usepackage{booktabs}
\usepackage{multirow}
\usepackage{amsmath}
\usepackage{amssymb}
\usepackage{amsthm}

\newtheorem{theorem}{Theorem}
\newtheorem{lemma}{Lemma}
\newtheorem{proposition}{Proposition}

\title{CertSkip-FPS: Certified Update Skipping with Fused Scale-Adaptive Execution for Exact Farthest Point Sampling}
\author{
Mingfan Zhao,
Wendong Mao\footnotemark[1],
Zhongfeng Wang\footnotemark[1]
}
\affiliations{
School of Integrated Circuits, Shenzhen Campus of Sun Yat-sen University, Shenzhen 518107, China\\
zhaomf7@mail2.sysu.edu.cn; maowd@mail.sysu.edu.cn;\\
wangzf83@mail.sysu.edu.cn
}

\begin{document}

\maketitle

\makeatletter
\insert\aaai@thanksins{\noindent\footnotesize
Accepted by the 41st Annual AAAI Conference
on Artificial \mbox{Intelligence} (AAAI-27).\quad
\textsuperscript{\textasteriskcentered}Corresponding author.}
\makeatother

\begin{abstract}
Farthest point sampling (FPS) is a commonly used and relatively simple downsampling operator in point-cloud networks, but it repeatedly updates the maintained nearest-sample distance for every point. As point clouds scale up, these full updates increasingly become a runtime bottleneck for large-scene inference. Existing throughput-oriented accelerators can reduce computation, but they often alter the sampling trajectory, breaking ordered-index consistency with a deployed FPS implementation and potentially degrading downstream task accuracy. To address this issue, we propose CertSkip-FPS, an FPS accelerator that skips a substantial amount of redundant distance-update computation while preserving the complete sampling order. Specifically, for safe skipping, a conservative point-to-axis-aligned bounding box (AABB) lower bound is used to determine whether an entire spatial leaf remains unchanged, allowing its distance updates to be safely skipped. For exact candidate maintenance, we design a fused-flat path that unifies skip-certificate evaluation, exact refresh of unresolved points, and winner reduction. For large-scale inputs, we further construct a monotone witness hierarchy. This hierarchy reduces global candidate-maintenance overhead by reusing still-valid exact shard champions. For scale adaptation, we design a deterministic dispatcher that selects one of the two exact execution paths based solely on problem scale. Theoretically, we prove certificate safety and complete ordered-index equivalence between CertSkip-FPS and FPS-CUDA under matched execution semantics. Experiments on an NVIDIA RTX~4090 GPU show that CertSkip-FPS preserves the task metrics of PointVector-L and PointNeXt-L on the S3DIS and ScanNet datasets while achieving 1.81--2.06$\times$ end-to-end speedups. In real-cloud operator benchmarks, it exactly reproduces all reference sequences and achieves a 5.08$\times$ weighted operator speedup. Moreover, comparable acceleration is observed on NVIDIA RTX 2080 Ti and A800 GPUs, which further demonstrates the generality of our method.
\end{abstract}

\begin{links}
  \link{Code (to be released)}{https://github.com/MingfanZhao/CertSkip-FPS}
\end{links}

\section{Introduction}

\begin{figure}[t]
\centering
\includegraphics[width=0.9361\linewidth]{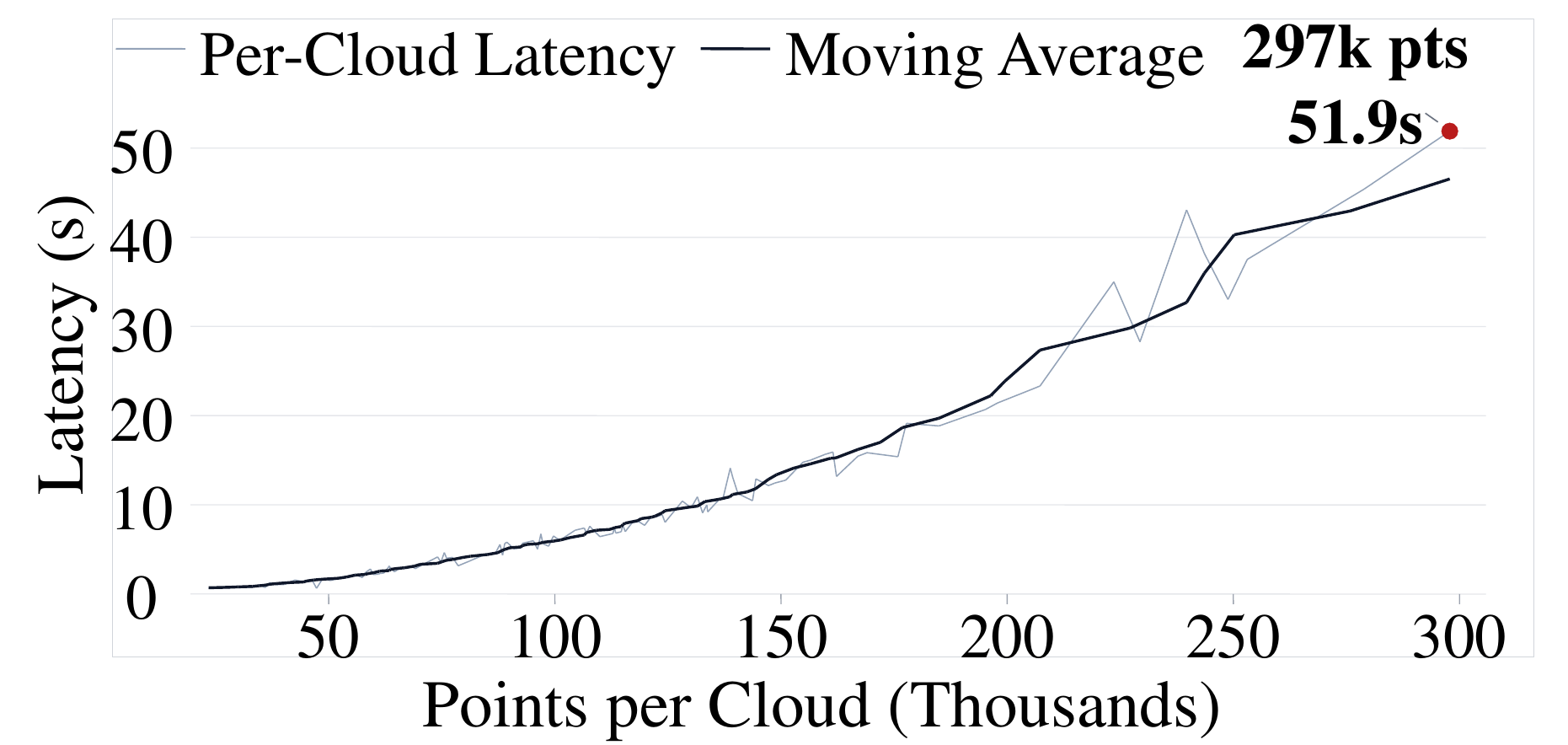}
\caption{Motivating FPS-CUDA scale effect on ScanNet validation with PointVector-L. Each point is one cloud sorted by point count, and baseline path latency includes the segmentation forward pass and repeated FPS calls. Larger clouds incur sharply higher latency.}
\label{fig:fpscuda-scale}
\end{figure}

Point clouds encode 3D geometry for autonomous-driving perception \cite{lang2019pointpillars}, place recognition \cite{uy2018pointnetvlad}, robotic manipulation \cite{liang2019pointnetgpd}, and indoor scene understanding \cite{qi2019votenet,armeni20163d,dai2017scannet}. Point-based learning has evolved from set encoders to hierarchical aggregation and attention \cite{qi2017pointnet,qi2017pointnetpp,thomas2019kpconv,zhao2021pointtransformer}. At larger scales, basic-operator efficiency increasingly constrains inference.

Hierarchical point-cloud networks repeatedly downsample and aggregate neighborhoods. FPS remains common in PointNet++, PointNeXt, and PointVector because farthest-first traversal expands coverage \cite{gonzalez1985clustering,qi2017pointnetpp,qian2022pointnext,deng2023pointvector}. For $N$ points and $M$ samples, dense FPS refreshes all nearest-sample distances each round, requiring $O(NM)$ evaluations. Repeated calls thus bottleneck large-scene inference \cite{han2023quickfps,fu2026flashfps,lee2025fastpoint}. Figure~\ref{fig:fpscuda-scale} shows this effect on complete ScanNet validation with PointVector-L.

Prior work spans different contracts: alternative samplers change point selection \cite{dovrat2019learning,lang2020samplenet,yan2020pointasnl,hu2020randlanet}, whereas FPS accelerators use specialized hardware, partitioning, spatial organization, fusion, prediction, pruning, and caching \cite{lin2021pointacc,li2022adjustable,han2023quickfps,han2024fusefps,lee2025fastpoint,fu2026flashfps}. RadiusFPS studies exact spherical-voxel pruning under matched initialization and ties \cite{yu2026radiusfps}. Across platforms and contracts, complete equality with a deployed CUDA operator is not guaranteed.
Ordered equality matters: sampled indices define downstream centers and neighborhoods, so trajectory changes alter later features. Similar coverage or rounded metrics cannot establish an exact replacement. Removing redundant updates without changing selected indices requires certified state retention and exact winner maintenance under the reference FP32 comparator.

To this end, we propose CertSkip-FPS, an exact FPS accelerator for commodity GPUs that reduces redundant distance updates while preserving FPS-CUDA's complete sampling order under matched execution conditions. Our contributions are:
\begin{itemize}
  \item We formulate a conservative block certificate and prove that certified skipping preserves FPS-CUDA's complete ordered-index semantics under matched execution conditions.
  \item We develop fused scale-adaptive execution: a minimum-information flat pass removes redundant scans, while monotone witness reuse reduces winner maintenance on large calls while preserving the exact global winner.
  \item We provide system-level, operator-level, and cross-GPU evidence: 1.81--2.06$\times$ end-to-end and 5.08$\times$ weighted operator speedup on RTX~4090, exact held-out and stress results, and exact, frozen 48-case replays on RTX~2080~Ti and A800 with comparable operator speedups over same-device FPS-CUDA and no device-specific tuning.
\end{itemize}

\section{Related Work}

\paragraph{Point-cloud networks and sampling.}
PointNet established direct set learning, and PointNet++ introduced hierarchical aggregation \cite{qi2017pointnet,qi2017pointnetpp}. KPConv and Point Transformer enrich local reasoning \cite{thomas2019kpconv,zhao2021pointtransformer}. PointNeXt and PointVector retain FPS, whereas RandLA-Net uses random sampling \cite{qian2022pointnext,deng2023pointvector,hu2020randlanet}. S-Net and SampleNet learn task-aware samples, while PointASNL adaptively refines FPS-initialized points \cite{dovrat2019learning,lang2020samplenet,yan2020pointasnl}. These task-aware methods suit settings in which selection or training may change. CertSkip-FPS instead accelerates the deployed FPS operator while preserving its complete ordered index sequence.

\begin{figure*}[!t]
\centering
\includegraphics[width=0.9008\textwidth]{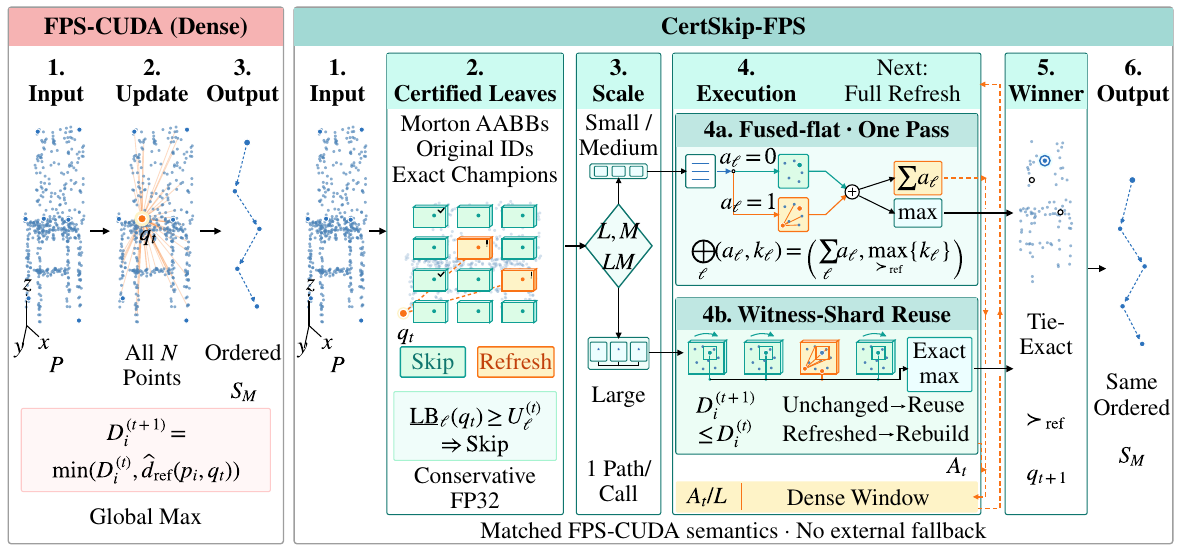}
\caption{CertSkip-FPS overview. Dense FPS refreshes all distances and globally reduces every iteration. CertSkip-FPS certifies Morton leaves, then uses a fused-flat path for small and medium calls or a witness hierarchy for large calls. Both paths exactly refresh unresolved candidates and use the FPS-CUDA comparator, preserving the complete ordered sequence.}
\label{fig:certskip-overview}
\end{figure*}

\paragraph{FPS acceleration and exact pruning.}
PointAcc maps point-cloud operations to hardware, while adjustable FPS partitions points for parallel approximate sampling \cite{lin2021pointacc,li2022adjustable}. QuickFPS combines two-level spatial buckets, merged and implicit computation, and an accelerator. FuseFPS fuses KD-tree construction with bucket sampling \cite{han2023quickfps,han2024fusefps}. FastPoint predicts distance trends, FlashFPS uses pruning and caching, and RadiusFPS applies exact spherical-voxel pruning under stated conditions \cite{lee2025fastpoint,fu2026flashfps,yu2026radiusfps}. CertSkip-FPS targets commodity-GPU software and complete FPS-CUDA ordered-index equivalence through conservative FP32 block certification, fused-flat reduction, monotone witness reuse, and scale-only routing.

\section{Method}

\paragraph{Overview.}

Figure~\ref{fig:certskip-overview} summarizes CertSkip-FPS. Given matched inputs and execution semantics, CertSkip-FPS Morton-orders points into spatial leaves with static AABBs and exact champions. Each iteration evaluates a conservative FP32 lower bound, retains certified leaf state, and refreshes all other leaves exactly. A scale-only dispatcher selects fused-flat reduction or monotone witness reuse with exact rebuilding of invalid shards. Both paths use the reference comparator, so routing affects runtime, not the ordered sequence.

\subsection{Exact Semantics and Certified Leaf Skipping}

\paragraph{Ordered-index semantics.}
Let $\widehat d_{\mathrm{ref}}(p,q)$ denote the FP32 squared-distance value produced by the reference FPS-CUDA primitive under its fixed operation order. For $P=\{p_i\}_{i=0}^{N-1}$ and selected prefix $S_t$, dense FPS maintains $D_i^{(t)}=\min_{s\in S_t}\widehat d_{\mathrm{ref}}(p_i,s)$ and, after receiving the newest sample $q_t$, applies
\begin{equation}
  D_i^{(t+1)}=\min\!\left(D_i^{(t)},\widehat d_{\mathrm{ref}}(p_i,q_t)\right).
  \label{eq:dense-update}
\end{equation}
The next sample is the maximum under a deterministic comparator $\succ_{\mathrm{ref}}$, whose full key is $(D_i,\rho_{\mathrm{ref}}(i),i)$. The fixed rank $\rho_{\mathrm{ref}}$ reproduces FPS-CUDA's reverse-lane reduction order, and $i$ supplies the original-index fallback. Exactness here means that $\operatorname{CertSkip\text{-}FPS}(P,M)=\operatorname{FPS\text{-}CUDA}(P,M)$ as complete ordered original-index sequences under the same seed, input order, FP32 distance primitive, initializer, and comparator.

\paragraph{Leaf state and certificate.}
We Morton-order the points, partition them into $L=\lceil N/K\rceil$ leaves $B_\ell$, preserve original indices, and store each leaf's static AABB $A_\ell$ and exact champion $(U_\ell,r_\ell)$. For a query $q$, the certificate is
\begin{equation}
\begin{aligned}
(U_\ell^{(t)},r_\ell^{(t)})
  &=\max_{\succ_{\mathrm{ref}}}\{(D_i^{(t)},i):i\in B_\ell\},\\
\operatorname{LB}^2(q,A_\ell)
  &=\sum_d\max\{a_\ell^d-q_d,0,q_d-b_\ell^d\}^{2},\\
B_\ell\text{ is skipped}
  &\Longleftrightarrow
  \underline{\operatorname{LB}}_\ell(q_t)\ge U_\ell^{(t)},
\end{aligned}
\label{eq:leaf-certificate}
\end{equation}
where the implemented bound obeys the finite-precision certificate contract
\begin{equation}
 \underline{\operatorname{LB}}_\ell(q)\le
 \min_{i\in B_\ell}\widehat d_{\mathrm{ref}}(p_i,q).
 \label{eq:fp32-lb-contract}
\end{equation}
The geometric AABB expression is the starting bound. Outward-rounded decoded boxes and a downward FP32 allowance enforce Eq.~\ref{eq:fp32-lb-contract}, and a leaf is refreshed whenever the guard is not established. Uncertified leaves apply Eq.~\ref{eq:dense-update} to every point and recompute their exact champion. Certificate metadata never substitutes for an exact winning distance. The claim covers inputs for which the matched FP32 distance and certificate primitives produce orderable values. Non-finite values and arithmetic overflow fall outside this contract.

\begin{theorem}[Certificate safety]
\label{thm:certificate-safety}
If $B_\ell$ satisfies Eq.~\ref{eq:leaf-certificate}, retaining its distances and champion is exactly equivalent to densely refreshing the leaf.
\end{theorem}
\begin{proof}
For every $i\in B_\ell$, Eq.~\ref{eq:fp32-lb-contract} gives $\widehat d_{\mathrm{ref}}(p_i,q_t)\ge\underline{\operatorname{LB}}_\ell(q_t)\ge U_\ell^{(t)}\ge D_i^{(t)}$, so Eq.~\ref{eq:dense-update} changes neither the distances nor the champion.
\end{proof}

\subsection{Exact Candidate Maintenance}

\paragraph{Fused-flat exact update.}
After certification or refresh, every leaf champion is exact. CertSkip-FPS consumes it immediately rather than materializing all champions for a second scan. With $a_\ell=1$ for a refreshed leaf and $k_\ell=(U_\ell,r_\ell)$, the sufficient product reduction is
\begin{equation}
 (a_1,k_1)\oplus(a_2,k_2)=
 \left(a_1+a_2,\max_{\succ_{\mathrm{ref}}}\{k_1,k_2\}\right).
 \label{eq:product-reduction}
\end{equation}
Its sum controls the dense-window guard and its ordered maximum returns the next sample.

\begin{lemma}[Tie-breaking equivalence]
\label{lem:tie-equivalence}
Reducing exact leaf champions with $\succ_{\mathrm{ref}}$ returns the same index as reducing all points with the FPS-CUDA comparator.
\end{lemma}
\begin{proof}
Every point is weakly dominated by the exact champion of its leaf. Conversely, the global FPS-CUDA winner belongs to one leaf and, under the same total order, must be that leaf's champion. Hence the two candidate sets have the same maximum, including all distance ties.
\end{proof}

\begin{theorem}[Fused exact-update equivalence]
\label{thm:fused-equivalence}
The fused certificate--refresh--selection pass returns the same active-leaf count and next index as materializing every exact post-update leaf champion and scanning them separately.
\end{theorem}
\begin{proof}
Theorem~\ref{thm:certificate-safety} makes retained leaves identical to dense refreshes, while unresolved leaves execute Eq.~\ref{eq:dense-update}. Thus every emitted key matches the separated procedure. Integer addition and maximum under a total order are associative, so Eq.~\ref{eq:product-reduction} produces the same count and, by Lemma~\ref{lem:tie-equivalence}, the same winner.
\end{proof}

\begin{proposition}[Flat-state probe lower bound]
\label{prop:flat-probe}
Without an auxiliary winner hierarchy, an exact selector storing one champion per leaf requires $\Omega(L)$ leaf-state probes in the worst iteration.
\end{proposition}
\begin{proof}
Suppose a selector omits one leaf. Construct two states identical on every observed leaf: in one, the omitted leaf is below the observed maximum; in the other, it is the unique maximum. The selector has identical observations and output in both states, so it fails on one. The fused pass meets this lower bound with one traversal in the stated flat-state model.
\end{proof}
When the active-leaf ratio remains above $\tau$, the internal dense window applies the exact update in Eq.~\ref{eq:dense-update} to every leaf within the selected CertSkip-FPS execution path.

\paragraph{Monotone witness hierarchy.}
For sufficiently large calls, leaves are divided into $S$ shards, each storing an exact champion and its witness leaf. Since
\begin{equation}
  D_i^{(t+1)}\le D_i^{(t)}
  \quad\Longrightarrow\quad U_\ell^{(t+1)}\le U_\ell^{(t)},
  \label{eq:monotone-state}
\end{equation}
the following reuse rule is exact.

\begin{lemma}[Witness validity]
\label{lem:witness-validity}
If a shard's witness leaf is unchanged, the stored shard champion remains exact under $\succ_{\mathrm{ref}}$.
\end{lemma}
\begin{proof}
The witness dominated the shard before the update and its complete ordered key is unchanged. Every competing key can only remain fixed or decrease by Eq.~\ref{eq:monotone-state}; therefore no competitor can overtake it. Unchanged ties retain the same total-order winner.
\end{proof}

A shard is invalidated only when its witness leaf is refreshed. It is then rebuilt from exact leaf champions before selection reduces the exact shard champions.

\subsection{Scale-Adaptive Dispatch and Overall Exactness}

\paragraph{Scale-only routing.}
The witness path is selected iff $L\ge40000$, $M\ge2048$, and $LM\ge2^{25}$. Otherwise, the fused-flat path is used. This fixed rule depends only on call dimensions, not dataset, model, coordinates, or task outputs. Because both paths expose the same exact state, a suboptimal route can affect runtime only.

\begin{theorem}[Adaptive ordered-index equivalence]
\label{thm:index-equivalence}
Under the certificate contract in Eq.~\ref{eq:fp32-lb-contract} and the same seed, input order, FP32 distance primitive, initializer, and $\succ_{\mathrm{ref}}$ as FPS-CUDA, adaptive CertSkip-FPS returns the identical ordered index sequence.
\end{theorem}
\begin{proof}
Induct over FPS iterations. The common seed supplies the same first point. Assume both algorithms have the same selected prefix and exact maintained state before iteration $t$. Theorem~\ref{thm:certificate-safety} shows that each skipped leaf is unchanged by a dense update; active and dense-window leaves execute Eq.~\ref{eq:dense-update}. The fused route exposes the same global winner by Theorem~\ref{thm:fused-equivalence}. The hierarchical route retains only valid witnesses by Lemma~\ref{lem:witness-validity}, rebuilds every invalid shard exactly, and reduces exact shard champions under the same comparator. Either route therefore selects the same next index as FPS-CUDA and establishes the invariant for iteration $t+1$. Induction gives equality of the complete ordered sequence. Routing changes only which exact procedure runs, so a suboptimal route can affect runtime but not the result.
\end{proof}

\paragraph{Algorithm and cost.}
Algorithm~\ref{alg:certskip} summarizes the scale-adaptive procedure: after selecting one exact execution path from problem scale, each iteration certifies or refreshes leaves and reduces exact candidates to append the next index. Let $A_t$ and $I_t$ denote active leaves and invalid shards. Dense FPS costs $O(NM)$. Fused-flat costs $O(N+ML+K\sum_tA_t)$, and witness maintenance adds $O(MS+(L/S)\sum_tI_t)$. The method uses an exact dense-window guard for unfavorable regimes and retains an overall $O(NM)$ worst-case bound.

\begin{algorithm}[!t]
\caption{Scale-Adaptive CertSkip-FPS}
\label{alg:certskip}
\begin{algorithmic}[1]
\REQUIRE Points $P$, sample count $M$, leaf size $K$, seed $q_0$
\STATE $Q\gets[q_0]$; initialize every $D_i$ with FPS-CUDA's matched sentinel.
\STATE Build Morton leaves and exact leaf champions; choose $\rho$ from $(L,M)$.
\STATE If $\rho$ is witness, build exact initial shard champions.
\FOR{$t=0$ to $M-2$}
  \STATE Certify or exactly refresh each leaf for $q_t$.
  \STATE Fused-flat: reduce leaf outputs with $\oplus$; \textbf{or}
  \STATE Witness: rebuild invalid shards and reduce exact champions.
  \STATE Update the exact dense-window guard; append $q_{t+1}$.
\ENDFOR
\RETURN $Q$ as the complete ordered original-index sequence.
\end{algorithmic}
\end{algorithm}

\section{Experiments}

\subsection{Experimental Setup}

\paragraph{Tasks and baselines.}
The primary evaluation uses S3DIS Area~5 (68 clouds) and the complete ScanNet validation set (312 clouds) with fixed PointVector-L and PointNeXt-L checkpoints. No model is retrained or fine-tuned. Only the inference-time sampler is replaced. We compare FPS-CUDA, Official QuickFPS-GPU, FlashFPS at 25\%, 50\%, and 75\% pruning, and CertSkip-FPS. FPS-CUDA supplies the ordered-index reference, whereas the other accelerated baselines permit implementation-distinct trajectories. The QuickFPS adapter was checked against its official standalone implementation on six real clouds spanning 48K--3.98M points. ShapeNetPart and ScanObjectNN additionally evaluate fixed-checkpoint integration on 1K--2K-point inputs.

\paragraph{Configuration and protocol.}
One configuration is frozen across datasets: $K=16$, absolute certificate allowance $10^{-6}$, dense guard $(\tau,R,W)=(0.85,2,8)$, 128 witness shards, and a 0.50 invalid-shard rebuild threshold. The minimum-size threshold is zero, so every call remains inside CertSkip-FPS. Primary experiments run on an exclusive RTX~4090 with 16 fixed Intel Xeon Gold 6430 CPU cores. Operator timings use identical coordinates and targets, CUDA events, 10 warmup calls, 20 repeated measurements, and profiler calls outside timed regions. The archived RTX~4090 runs are matched by configuration key plus coordinate and reference-index hashes. The RTX~2080~Ti and NVIDIA A800 80GB PCIe replays use the same frozen 48-case manifest and FPS-CUDA-first timing order without device-specific algorithmic tuning. Only the CUDA extension is recompiled for the corresponding architecture. End-to-end latency accumulates GPU-synchronized model-forward time over all evaluation calls. Operator latency measures sampling on fixed inputs. Implementation, timing, and supplementary comparison details are provided in the technical appendix.

\begin{table*}[!t]
\centering
{
\footnotesize
\renewcommand{\arraystretch}{0.92}
\setlength{\tabcolsep}{2.6pt}
\textbf{(a) Complete semantic-segmentation accuracy.}\\[2pt]
\begin{tabular}{lllcrrrr}
\toprule
Dataset & Backbone & Method & Eq. & OA & mAcc & mIoU & $\Delta$mIoU \\
\midrule
\multirow{12}{*}{S3DIS}
& \multirow{6}{*}{PointVector-L} & FPS-CUDA (baseline; NeurIPS'17) & Ref. & 90.97 & 76.75 & 70.83 & 0.00 \\
& & QuickFPS-GPU (TCAD'23) & No & 90.92 & 76.65 & 70.74 & -0.09 \\
& & FlashFPS-25\% (DAC'26) & No & 90.93 & 76.74 & 70.79 & -0.04 \\
& & FlashFPS-50\% (DAC'26) & No & 90.84 & 76.56 & 70.55 & -0.28 \\
& & FlashFPS-75\% (DAC'26) & No & 90.70 & 76.32 & 70.27 & -0.56 \\
& & CertSkip-FPS (ours) & Yes & \textbf{90.97} & \textbf{76.75} & \textbf{70.83} & \textbf{0.00} \\
\cmidrule(lr){2-8}
& \multirow{6}{*}{PointNeXt-L} & FPS-CUDA (baseline; NeurIPS'17) & Ref. & 90.09 & 75.76 & 69.33 & 0.00 \\
& & QuickFPS-GPU (TCAD'23) & No & 90.08 & 75.76 & 69.30 & -0.03 \\
& & FlashFPS-25\% (DAC'26) & No & 90.05 & 75.70 & 69.21 & -0.12 \\
& & FlashFPS-50\% (DAC'26) & No & 90.00 & 75.60 & 69.13 & -0.20 \\
& & FlashFPS-75\% (DAC'26) & No & 89.92 & 75.48 & 69.01 & -0.32 \\
& & CertSkip-FPS (ours) & Yes & \textbf{90.09} & \textbf{75.76} & \textbf{69.33} & \textbf{0.00} \\
\midrule
\multirow{12}{*}{ScanNet}
& \multirow{6}{*}{PointVector-L} & FPS-CUDA (baseline; NeurIPS'17) & Ref. & 89.11 & 77.96 & 70.05 & 0.00 \\
& & QuickFPS-GPU (TCAD'23) & No & 89.03 & 77.84 & 69.85 & -0.20 \\
& & FlashFPS-25\% (DAC'26) & No & 89.06 & 77.88 & 69.96 & -0.09 \\
& & FlashFPS-50\% (DAC'26) & No & 88.98 & 77.77 & 69.84 & -0.21 \\
& & FlashFPS-75\% (DAC'26) & No & 88.84 & 77.34 & 69.43 & -0.62 \\
& & CertSkip-FPS (ours) & Yes & \textbf{89.11} & \textbf{77.96} & \textbf{70.05} & \textbf{0.00} \\
\cmidrule(lr){2-8}
& \multirow{6}{*}{PointNeXt-L} & FPS-CUDA (baseline; NeurIPS'17) & Ref. & 89.03 & 78.54 & 70.33 & 0.00 \\
& & QuickFPS-GPU (TCAD'23) & No & 89.02 & 78.54 & 70.33 & 0.00 \\
& & FlashFPS-25\% (DAC'26) & No & \textbf{89.09} & \textbf{78.58} & \textbf{70.42} & \textbf{+0.09} \\
& & FlashFPS-50\% (DAC'26) & No & 89.00 & 78.44 & 70.27 & -0.06 \\
& & FlashFPS-75\% (DAC'26) & No & 88.85 & 78.19 & 69.94 & -0.39 \\
& & CertSkip-FPS (ours) & Yes & 89.03 & 78.54 & 70.33 & 0.00 \\
\bottomrule
\end{tabular}
\\[5pt]
\textbf{(b) Application-level end-to-end latency.}\\[2pt]
\begin{tabular}{llccc}
\toprule
Dataset & Backbone & FPS-CUDA (baseline) avg. & CertSkip-FPS (ours) avg. & Speedup \\
\midrule
\multirow{2}{*}{S3DIS} & PointVector-L & 30.714 & 16.936 & 1.81$\times$ \\
& PointNeXt-L & 30.533 & 16.779 & 1.82$\times$ \\
\midrule
\multirow{2}{*}{ScanNet} & PointVector-L & 9.044 & 4.469 & 2.02$\times$ \\
& PointNeXt-L & 8.901 & 4.325 & 2.06$\times$ \\
\bottomrule
\end{tabular}
}
\caption{Primary task accuracy and end-to-end runtime on RTX~4090. Eq. in panel (a) denotes complete ordered-index equivalence to FPS-CUDA. Accuracy is in percent; panel (b) reports application-level average latency in seconds per cloud.}
\label{tab:main-results}
\end{table*}

\paragraph{Cross-task scope.}
Fixed-checkpoint PointNeXt-S tests on ShapeNetPart \cite{yi2016shapenetpart} and ScanObjectNN \cite{uy2019scanobjectnn} preserve both reported metrics exactly (Table~\ref{tab:cross-task}). These 1K--2K-point tests evaluate cross-task integration and metric preservation, while runtime analysis focuses on the large-cloud benchmarks.

\subsection{Accuracy and Exactness Results}

With fixed per-method evaluation seeds, Table~\ref{tab:main-results} reports CertSkip-FPS task metrics identical to FPS-CUDA at the reported two-decimal precision, together with 1.81--2.06$\times$ end-to-end speedups and a 1.94$\times$ aggregate speedup. Theorem~\ref{thm:index-equivalence} establishes ordered-index equivalence. The 120 paired operator comparisons, matched cross-GPU hashes, and the stress suite provide the corresponding implementation-level evidence. Rounded metrics alone cannot establish sequence equivalence: the evaluated QuickFPS-GPU implementation differs from FPS-CUDA on all 120 directly compared complete sequences.

\FloatBarrier

\begin{table}[!t]
\centering
{
\footnotesize
\setlength{\tabcolsep}{2.4pt}
\begin{tabular}{llrr}
\toprule
Task & Method & Main metric & Secondary metric \\
\midrule
\multirow{2}{*}{ShapeNetPart} & FPS-CUDA & I-mIoU 86.73 & C-mIoU 84.23 \\
& CertSkip-FPS & I-mIoU 86.73 & C-mIoU 84.23 \\
\midrule
\multirow{2}{*}{ScanObjectNN} & FPS-CUDA & OA 88.17 & mAcc 86.79 \\
& CertSkip-FPS & OA 88.17 & mAcc 86.79 \\
\bottomrule
\end{tabular}
}
\caption{Cross-task integration on small point clouds. I/C denotes instance/class mIoU.}
\label{tab:cross-task}
\end{table}

\subsection{Direct FPS-Operator Benchmark}

We isolate sampling on 20 S3DIS and 20 ScanNet scenes at $M=N/4,N/8,N/16$, yielding 120 configurations with identical coordinates and target counts. Timings use CUDA events after warmup, and we compare every measured output with FPS-CUDA. Operator speedups exceed end-to-end gains because model and neighborhood-processing costs are unchanged.

\begin{table}[!t]
\centering
{
\footnotesize
\setlength{\tabcolsep}{1.7pt}
\begin{tabular}{llrrrr}
\toprule
Dataset & Ratio & Mean $N$ & FPS (ms) & Ours (ms) & Speedup \\
\midrule
\multirow{3}{*}{S3DIS} & $N/4$ & \multirow{3}{*}{1,000,390} & 79,943.07 & 15,605.24 & \textbf{5.12$\times$} \\
& $N/8$ & & 39,976.15 & 7,737.29 & \textbf{5.17$\times$} \\
& $N/16$ & & 19,984.17 & 3,849.07 & \textbf{5.19$\times$} \\
\midrule
\multirow{3}{*}{ScanNet} & $N/4$ & \multirow{3}{*}{158,590} & 1,333.53 & 455.26 & \textbf{2.93$\times$} \\
& $N/8$ & & 666.33 & 229.78 & \textbf{2.90$\times$} \\
& $N/16$ & & 333.73 & 116.84 & \textbf{2.86$\times$} \\
\bottomrule
\end{tabular}
}
\caption{Per-ratio FPS-operator latency on RTX~4090: 20 clouds per dataset, 40 total. All 120 complete sequences match FPS-CUDA. Speedups are highlighted in bold.}
\label{tab:operator-ratio}
\end{table}

\begin{table}[!t]
\centering
{
\footnotesize
\setlength{\tabcolsep}{2.5pt}
\begin{tabular}{@{}lrrr@{}}
\toprule
Configuration / comparison &
\multicolumn{1}{c}{S3DIS} &
\multicolumn{1}{c}{ScanNet} &
\multicolumn{1}{c}{Overall} \\
\midrule
\multicolumn{4}{@{}l}{\textbf{Summed runtime (s) $\downarrow$}} \\
\addlinespace[1pt]
FPS-CUDA (baseline) & 2798.068 & 46.672 & 2844.740 \\
Basic & 664.010 & 22.153 & 686.164 \\
Fused-flat & 605.946 & 16.040 & 621.986 \\
Full (CertSkip-FPS) & \textbf{543.832} & \textbf{16.038} & \textbf{559.870} \\
\addlinespace[2pt]
\multicolumn{4}{@{}l}{\textbf{Speedup ($\times$) $\uparrow$}} \\
\addlinespace[1pt]
CertSkip-FPS over FPS-CUDA &
\multicolumn{1}{c}{5.145$\times$} &
\multicolumn{1}{c}{2.910$\times$} &
\multicolumn{1}{c}{5.081$\times$} \\
CertSkip-FPS over Fused-flat &
\multicolumn{1}{c}{1.114$\times$} &
\multicolumn{1}{c}{1.000$\times$} &
\multicolumn{1}{c}{1.111$\times$} \\
\bottomrule
\end{tabular}
}
\caption{Component ablation on the same 120 hash-matched configurations, using summed runtimes (s) from archived runs. Basic separates certified update and winner scans. Fused-flat fuses them, and Full adds the scale gate and monotone witness hierarchy. Speedups are $T_{\mathrm{reference}}/T_{\mathrm{CertSkip\text{-}FPS}}$. Bold marks the lowest runtime per column.}
\label{tab:operator-ablation}
\end{table}

Table~\ref{tab:operator-ratio} shows a stable gain across all three sampling ratios: 5.12--5.19$\times$ on S3DIS and 2.86--2.93$\times$ on ScanNet, with every complete sequence identical. Table~\ref{tab:operator-ablation} isolates the two execution contributions. Fusion reduces certificate metadata traffic on both datasets. The complete CertSkip-FPS method is 1.114$\times$ faster than Fused-flat on larger S3DIS workloads, while the scale gate retains fused-flat on ScanNet, where final timings are effectively identical. Overall, the ratio of summed FPS-CUDA and CertSkip-FPS times is 5.08$\times$, with all 120 sequences matched. The profiler measures a 99.985\% skip rate. Certificate safety establishes that the skipped distance evaluations are unnecessary.

\begin{figure}[t]
\centering
\includegraphics[width=\linewidth]{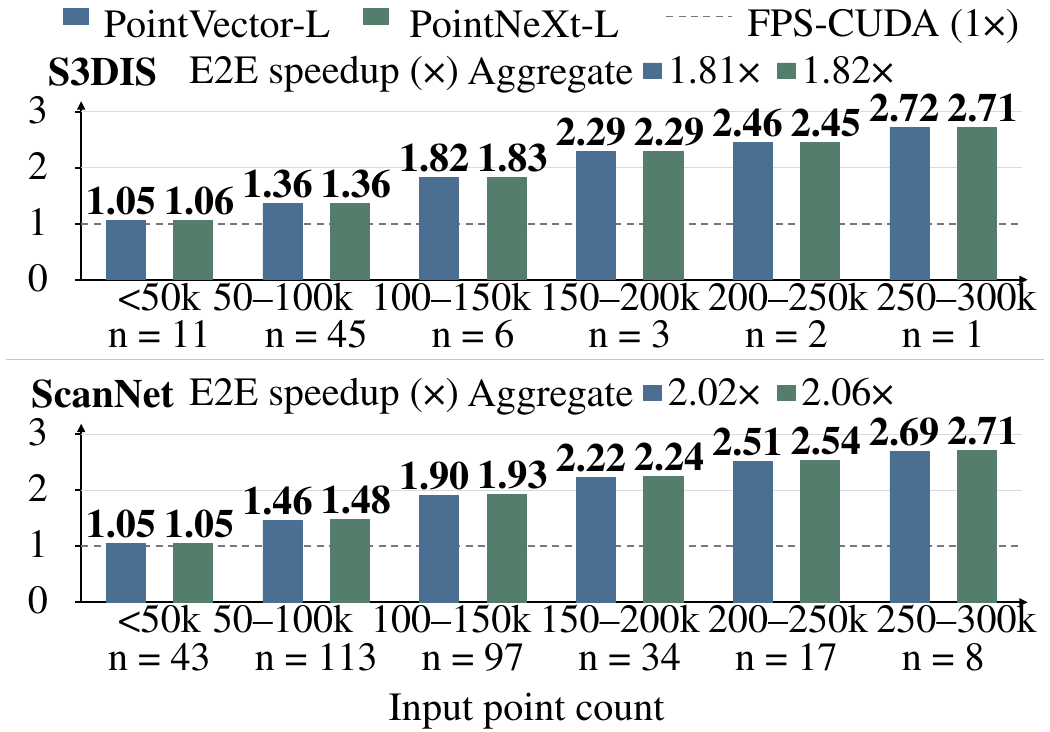}
\caption{End-to-end speedup by point count on RTX~4090 for each dataset--backbone pair. CertSkip-FPS remains active in every bin.}
\label{fig:speedup-histogram}
\end{figure}

\begin{figure*}[!t]
\centering
\includegraphics[width=0.9108\textwidth]{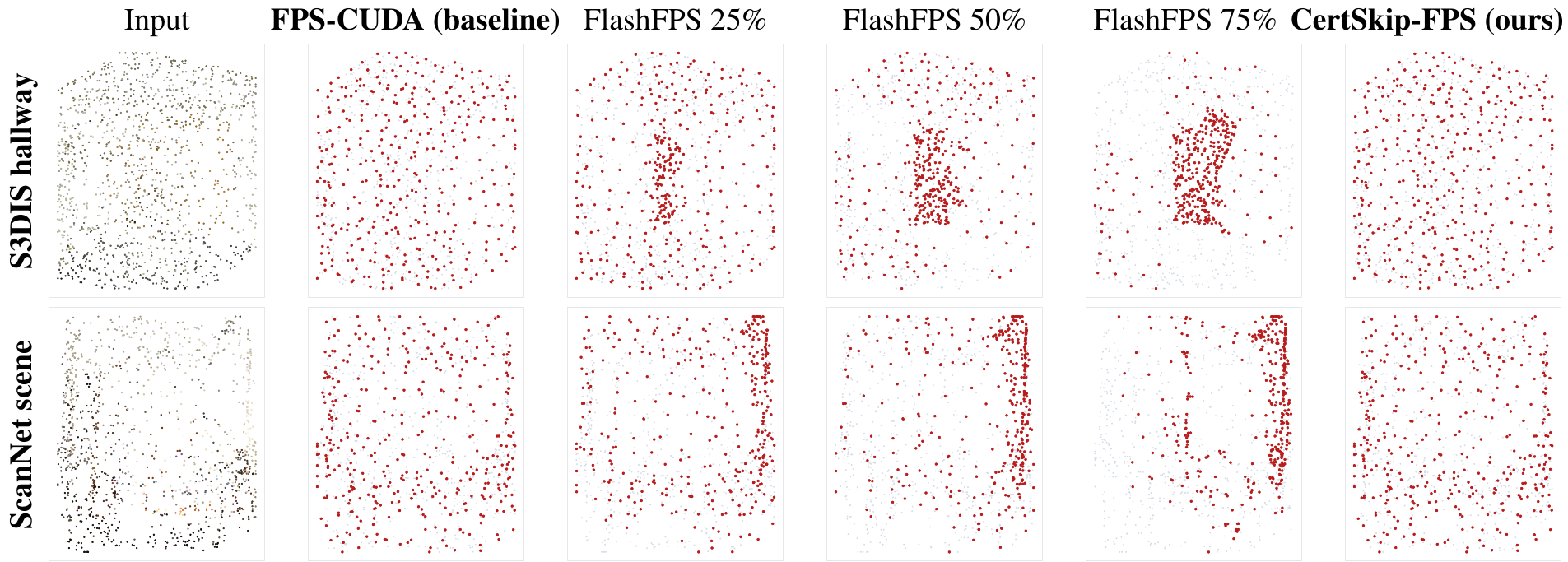}
\caption{Qualitative sampling patterns on S3DIS (top) and ScanNet (bottom). The vector panels compare the common input with FPS-CUDA, three FlashFPS pruning levels, and CertSkip-FPS. CertSkip-FPS visually matches the reference pattern. Separate operator tests verify complete ordered-index agreement using output-index hashes.}
\label{fig:qualitative-exactness}
\end{figure*}

\paragraph{Cross-GPU portability.}
We replay the frozen configuration on RTX~2080~Ti and NVIDIA A800 without GPU-specific tuning. The 48 real-cloud configurations were fixed before either replay. They are matched to the RTX~4090 archive by coordinate hash, sampling ratio, dispatch route, and complete output-index hash.

\begin{table}[!t]
\centering
{
\footnotesize
\setlength{\tabcolsep}{1.5pt}
\begin{tabular}{@{}lrrrr@{}}
\toprule
GPU / architecture & Op. weighted & Op. median & S3 E2E & SN E2E \\
\midrule
RTX~4090 / Ada & 4.977$\times$ & 3.341$\times$ & 1.820$\times$ & 2.058$\times$ \\
RTX~2080~Ti / Turing & 5.560$\times$ & 3.595$\times$ & 1.949$\times$ & 2.180$\times$ \\
A800 / Ampere & 6.324$\times$ & 2.660$\times$ & 1.571$\times$ & 1.774$\times$ \\
\bottomrule
\end{tabular}
}
\caption{Cross-GPU portability with frozen settings. Operator speedups over same-device FPS-CUDA use summed-time ratios (weighted) and medians across 48 matched cases. E2E uses complete PointNeXt-L splits. All 48 complete ordered-index sequences match FPS-CUDA on every GPU.}
\label{tab:cross-gpu}
\end{table}

Table~\ref{tab:cross-gpu} shows all matched cases are faster than same-device FPS-CUDA on all three GPUs and reproduce local and cross-GPU index sequences. Weighted operator speedups are 4.977$\times$, 5.560$\times$, and 6.324$\times$ on RTX~4090, RTX~2080~Ti, and A800, respectively. The corresponding per-configuration medians are 3.341$\times$, 3.595$\times$, and 2.660$\times$. The RTX~4090 value here uses the matched 48-case subset, whereas the 5.08$\times$ primary result uses all 120 cases. On A800, complete-split PointNeXt-L speedups are 1.571$\times$ on S3DIS and 1.774$\times$ on ScanNet, yielding 1.680$\times$ overall and a 40.5\% cumulative-time reduction. The frozen configuration still delivers substantial end-to-end acceleration on A800 without device-specific tuning, with somewhat lower gains than on the two RTX GPUs. The supplement reports subgroup, retention, and largest-scene sensitivity analyses that explain workload weighting in the weighted and median results. E2E replays quantify application latency and task metrics, while the matched operator suite verifies ordered-index equivalence.

\paragraph{Scale trend.}
All bins in Figure~\ref{fig:speedup-histogram} remain above one without an external fallback. Below 50k points, fixed certificate costs limit the gain to about 1.05$\times$. The benefit rises with scale and reaches about 2.71$\times$ at 250k--300k points, reflecting better amortization of fixed costs within flat execution. This figure groups network inputs recorded by the E2E logs, whereas the isolated operator benchmark evaluates a separately frozen real-cloud coordinate suite.

\subsection{Scale-Only Routing and Exactness Stress Tests}

\begin{table}[!t]
\centering
{
\footnotesize
\setlength{\tabcolsep}{2.5pt}
\begin{tabular}{@{}lrrrrr@{}}
\toprule
Split &
\shortstack{Selected\\F/W} &
\shortstack{Faster\\selections} &
\shortstack{Selected-route\\speedup ($\times$) $\uparrow$} &
\shortstack{Oracle\\gap $\downarrow$} &
\shortstack{Index\\exact $\uparrow$} \\
\midrule
S3DIS & 12/24 & 32/36 & 1.1286$\times$ & 0.032\% & 100\% \\
ScanNet & 36/0 & 36/36 & 1.1605$\times$ & 0.000\% & 100\% \\
\midrule
Overall & 48/24 & 68/72 & 1.1293$\times$ & 0.032\% & 100\% \\
\bottomrule
\end{tabular}
}
\caption{Scale-only routing on 72 held-out configurations. F/W counts selected fused-flat/witness routes; speedup is $\sum T_{\mathrm{opposite}}/\sum T_{\mathrm{selected}}$ ($1\times$ denotes parity). Gap is to the paired-path oracle.}
\label{tab:heldout-routing}
\end{table}

Table~\ref{tab:heldout-routing} reports both paths exact across 72 held-out configurations spanning 32,788--4,481,021 points. Using only $(N,M,L)$, the dispatcher selects the faster path in 68/72 cases. Its selections are 1.129$\times$ faster in aggregate than the per-configuration opposite exact routes, with an observed paired-path oracle gap below 0.1\%. The mean skip ratio is 99.855\%.

The regular stress grid uses point counts 15--17, 31--33, 255--257, 1,023--1,025, and 4,096; batches 1, 2, and 4; target ratios $N/4$ and $N/16$; forced-flat, forced-witness, and adaptive routing; and random, exact-tie, all-equal, duplicate, collinear, grid, symmetric, small-scale, and large-scale inputs. Complete ordered sequences match in all 2,106 cases on each of the three evaluated GPUs: 702/702 per batch size, 702/702 per routing mode, and 234/234 per input family. Two additional $N=640{,}000$, $M=2{,}500$ random and tie-heavy adaptive cases enter witness mode and match 2/2 on each GPU. Inputs or intermediate arithmetic producing non-orderable FP32 values are outside the exactness contract.

Figure~\ref{fig:qualitative-exactness} further compares the sampling patterns produced by FPS-CUDA, three FlashFPS pruning levels, and CertSkip-FPS on common S3DIS and ScanNet inputs.

\paragraph{Workspace scaling.}
We evaluate workspace pressure on the lower-memory RTX~2080~Ti.
Table~\ref{tab:workspace-compact} compares isolated and complete-model memory. Although the isolated CertSkip-FPS allocation delta grows with $N$, the complete PointNeXt-L process peak increases by only 30 MiB (0.351\%). All evaluated outputs match FPS-CUDA. All memory values are reported in mebibytes (MiB), where $1\,\mathrm{MiB}=2^{20}$ bytes.

\begin{table}[!t]
\centering
{
\footnotesize
\renewcommand{\arraystretch}{0.94}
\textbf{(a) Isolated FPS cold calls.}\\[2pt]
\begingroup
\setlength{\tabcolsep}{0pt}
\begin{tabular*}{\linewidth}{@{\extracolsep{\fill}}lccc@{}}
\toprule
\multicolumn{1}{@{}l}{$N$} & CertSkip-FPS route & Speedup $\uparrow$ & \multicolumn{1}{r@{}}{Peak alloc. $\Delta$ (MiB)} \\
\midrule
50,000 & Flat & 1.828$\times$ & 0.199/4.226 \\
100,000 & Flat & 1.886$\times$ & 0.390/9.159 \\
300,000 & Flat & 2.729$\times$ & 1.152/25.836 \\
640,000 & Witness & 3.145$\times$ & 2.449/54.412 \\
1,000,000 & Witness & 3.438$\times$ & 3.823/84.666 \\
4,000,000 & Witness & 4.016$\times$ & 16.008/337.538 \\
\bottomrule
\end{tabular*}
\endgroup

\textbf{(b) Complete-model E2E: PointNeXt-L / S3DIS Area~5.}\\[2pt]
\begin{tabular*}{\linewidth}{@{\extracolsep{\fill}}lccc@{}}
\toprule
Metric &
\shortstack{FPS-\\CUDA} &
\shortstack{CertSkip-\\FPS} &
\shortstack{Increase over\\FPS-CUDA} \\
\midrule
\shortstack[l]{PID-level NVML\\peak (MiB)} &
8550 & 8580 & $+30$ (0.351\%) \\
\bottomrule
\end{tabular*}
}
\caption{RTX~2080~Ti memory audit. (a) Isolated FPS cold calls at $M=N/16$ (capped at 2048); speedup is CertSkip-FPS over FPS-CUDA. ``Peak alloc. $\Delta$'' denotes the peak allocation delta, reported as FPS-CUDA/CertSkip-FPS. (b) Full-split PointNeXt-L inference on S3DIS Area~5; PID-level process peaks are maxima over two independent runs per method. Full protocols are supplementary.}
\label{tab:workspace-compact}
\end{table}

\subsection{Limitations}

CertSkip-FPS targets deterministic exact FPS, whereas approximate methods can trade sequence equivalence for higher throughput. RadiusFPS is the closest conceptual exact baseline, but it was not part of the frozen implementation suite, so we do not claim a direct head-to-head result. Small clouds offer modest gains because metadata and launch costs compete with an already cheap dense kernel. The hierarchy raises the isolated four-million-point peak-allocation delta from 16.008 to 337.538 MiB. In full-split PointNeXt-L inference on S3DIS Area~5, however, the PID-level process peak increases by only 30 MiB (0.351\%), leaving 2684 MiB of device headroom. The fixed $K=16$ and 128-shard settings are robust rather than per-input optima. Evaluation covers three NVIDIA architectures---Turing, Ampere, and Ada---rather than other GPU vendors or arbitrary architectures, and the observed speedup magnitude remains architecture- and workload-dependent. The exactness contract excludes non-orderable FP32 arithmetic.

\section{Conclusion}

We presented CertSkip-FPS, which combines AABB-certified update skipping, fused exact refresh and reduction, and scale-triggered monotone witness reuse. Every route preserves FPS-CUDA's ordered indices under the stated finite-FP32 and tie semantics. The frozen implementation maintains task metrics, achieves 1.81--2.06$\times$ end-to-end and 5.08$\times$ weighted operator speedup on RTX~4090, and remains exact with comparable operator speedups over same-device FPS-CUDA on matched RTX~2080~Ti and A800 suites without device-specific tuning. Across the evaluated Turing, Ampere, and Ada GPUs, the frozen configuration delivers exact sampling and acceleration with architecture-dependent speedup magnitudes. Ablation, held-out routing, and stress tests connect the gains to the proposed exact execution mechanisms.

\section*{Acknowledgments}
This work was supported in part by the National Natural Science Foundation of China under Grant 62504260, in part by the Guangdong Basic and Applied Basic Research Foundation under Grant 2025B1515130002, in part by the Jiangsu Provincial Science and Technology Major Special Project BG2024032, and in part by Shenzhen Science and Technology Program under Grants ZDCY20250901112302003 and ZDCY20250901112804006.

We used GPT to polish the language of this paper. All AI-assisted revisions were carefully reviewed by the authors.

\bibliography{aaai2027}

\clearpage
\begingroup
\raggedbottom
\makeatletter
\setlength{\@fptop}{0pt}
\setlength{\@fpsep}{12pt plus 2pt minus 2pt}
\setlength{\@fpbot}{0pt plus 1fil}
\setlength{\@dblfptop}{0pt}
\setlength{\@dblfpsep}{12pt plus 2pt minus 2pt}
\setlength{\@dblfpbot}{0pt plus 1fil}
\makeatother
\setlength{\dblfloatsep}{8pt}
\setlength{\dbltextfloatsep}{12pt}
\newcommand{\suppTableSmall}{0.50\textwidth}
\newcommand{\suppTableMedium}{0.60\textwidth}
\newcommand{\suppTableLarge}{0.85\textwidth}
\begin{center}
{\LARGE\bfseries Supplementary Material for CertSkip-FPS}
\end{center}
\setcounter{section}{0}
\setcounter{subsection}{0}
\setcounter{figure}{0}
\setcounter{table}{0}
\setcounter{equation}{0}
\setcounter{algorithm}{0}
\setcounter{theorem}{0}
\setcounter{lemma}{0}
\setcounter{proposition}{0}
\renewcommand{\thetable}{S\arabic{table}}
\renewcommand{\thefigure}{S\arabic{figure}}
\renewcommand{\thealgorithm}{S\arabic{algorithm}}
This document provides a self-contained proof record, expanded algorithms and protocols, and the detailed result rows that do not fit in the main paper. It uses the final name \emph{CertSkip-FPS}, which refers to the same frozen implementation recorded in the archived experiments. The implementation and measurement details below refer to that frozen configuration.

\section{Complete Correctness Arguments}

\subsection{Definitions and finite-precision contract}
Let $\widehat d_{\mathrm{ref}}(p,q)$ be the FP32 squared-distance value produced by the reference FPS-CUDA primitive under its fixed operation order. For $P=\{p_i\}_{i=0}^{N-1}$ and selected prefix $S_t$, let
\begin{equation}
\begin{aligned}
D_i^{(t)}&=\min_{s\in S_t}\widehat d_{\mathrm{ref}}(p_i,s),\\
D_i^{(t+1)}&=\min\!\left(D_i^{(t)},\widehat d_{\mathrm{ref}}(p_i,q_t)\right).
\end{aligned}
\label{supp:eq:dense}
\end{equation}
The reference comparator $\succ_{\mathrm{ref}}$ orders the full key $(D_i,\rho_{\mathrm{ref}}(i),i)$, where the fixed rank $\rho_{\mathrm{ref}}$ reproduces FPS-CUDA's reverse-lane reduction order and $i$ supplies its original-index fallback. Thus it is a deterministic total order. The exactness claim assumes identical input order, seed, FP32 distance primitive, initializer, and comparator. It covers inputs for which both reference-distance and certificate arithmetic produce orderable values. Non-finite values and arithmetic overflow fall outside this contract.

Points are Morton-ordered into leaves $B_\ell$ of at most $K$ points while retaining original indices. Leaf $\ell$ stores its static AABB $A_\ell$ and exact champion
\begin{equation}
(U_\ell^{(t)},r_\ell^{(t)})=
\max_{\succ_{\mathrm{ref}}}\{(D_i^{(t)},i):i\in B_\ell\}.
\label{supp:eq:champion}
\end{equation}
For query $q$, the exact point-to-box lower bound is
\begin{equation}
\operatorname{LB}^2(q,A_\ell)=
\sum_{d\in\{x,y,z\}}\max\{a_\ell^d-q_d,0,q_d-b_\ell^d\}^{2}.
\label{supp:eq:lb}
\end{equation}
The implementation contract is
\begin{equation}
\underline{\operatorname{LB}}_\ell(q)\le
\min_{i\in B_\ell}\widehat d_{\mathrm{ref}}(p_i,q).
\label{supp:eq:fp32-lb-contract}
\end{equation}
The real-valued AABB expression motivates the bound, but Eq.~\ref{supp:eq:fp32-lb-contract}---not merely a real-arithmetic inequality---is the condition used by the proof. The flat path reduces the evaluated FP32 bound by a downward allowance. The hierarchical path additionally decodes outward-rounded boxes. A leaf is refreshed whenever this conservative guard cannot be established.

\paragraph{FP32 implementation and rounding model.}
The frozen guard is
\[
g_\ell=\operatorname{fl}\!\left(\widehat b_\ell-
 \max\{\epsilon,\operatorname{fl}(\alpha|\widehat b_\ell|)\}\right),
\]
where $\widehat b_\ell$ is the evaluated squared box bound, $\epsilon$ and $\alpha$ are the binary32 literals \texttt{1e-6f} and \texttt{1e-4f}, and a non-dense leaf is refreshed iff $g_\ell<U_\ell$. This guard instantiates the lower bound in Eq.~\ref{supp:eq:fp32-lb-contract}. For the following rounding argument, use round-to-nearest binary32 arithmetic with finite normal nonzero intermediates, positive normal quantization scales, and no fast-math reassociation. Zero gaps are exact. Let $u=2^{-24}$ and $\gamma_k=ku/(1-ku)$. For the flat path, the exact box contains its points, so each real component gap lower-bounds every point's absolute coordinate difference.

The witness path stores an origin $o$ and scale $s$ on each axis. The range division is followed by \texttt{nextafterf} toward \texttt{1e30f} and a coverage check. With $0<s<10^{30}$ in the stated model, the real normalized coordinates $z=(p-o)/s$ satisfy $0\le z\le65535/(1-u)<65536$. The two-operation normalization has error at most $\gamma_2\,65536<0.008$ bins. The encoded lower endpoint uses floor minus two bins and the upper uses ceil plus two, followed by clamping and outward coverage correction. The lower endpoint remains below the normalized leaf minimum. Clamping the upper endpoint to 65535 can leave at most one real bin uncovered under the bound above. The query-gap calculation removes four bins. Its two subtraction roundings contribute less than $\gamma_2\,65541<0.008$ bins, so the four-bin allowance exceeds the possible endpoint deficit and normalization/gap errors. The resulting nonnegative component gap, before multiplication by $s$, is conservative for every point in the leaf. The allowance is measured in quantization bins, not FP32 ULPs.

For either path, writing $R_i=\|p_i-q\|^2$, the nonnegative products and sums give $\widehat b_\ell\le(1+\gamma_8)R_i$ and $\widehat d_{\mathrm{ref}}(p_i,q)\ge(1-\gamma_8)R_i$. This conservative bound also allows fused multiply-add without algebraic reassociation. If the guarded subtraction is nonpositive, safety is immediate. Otherwise its upper factor obeys
\[
\begin{aligned}
&(1+u)\bigl(1-\alpha(1-u)\bigr)(1+\gamma_8)\\
&\hspace{12mm}<1-\gamma_8,
\end{aligned}
\]
which establishes $g_\ell\le\widehat d_{\mathrm{ref}}(p_i,q)$. The two factors are approximately 0.99990054 and 0.99999952. Thus the existing certificate-safety proof applies under this numerical model and the exact-state invariant. The reference \texttt{1e10f} distance initialization is retained, and refreshed distances use original FP32 coordinates, not quantized coordinates.

\paragraph{Reference tie-order derivation.}
Let $T=2^b$ be the reference thread stride. Thread $a$ visits original indices $a,a+T,\ldots$ and replaces its local winner only on a strict distance increase, retaining the smallest original index in a local tie. The reduction combines offsets $T/2,T/4,\ldots,1$ and retains the left candidate on equal distances. Consequently its leaf-priority sequence is bit-reversed: for $T=8$ it is $0,4,2,6,1,5,3,7$. Induction over the reduction levels gives $\rho_{\mathrm{ref}}(i)=\operatorname{bitreverse}_b(i\bmod T)$. The implementation therefore prefers larger distance, then smaller $\rho_{\mathrm{ref}}$, then smaller original index. Morton position and the accelerator kernel's physical thread count do not replace the reference stride. This derives the comparator used in the existing tie-breaking lemma.

\subsection{Certificate safety}
\begin{theorem}[Certificate safety]
If $\underline{\operatorname{LB}}_\ell(q_t)\ge U_\ell^{(t)}$, retaining every distance and the champion of $B_\ell$ is exactly equivalent to densely refreshing the leaf.
\end{theorem}
\begin{proof}
For every $i\in B_\ell$,
\[
\widehat d_{\mathrm{ref}}(p_i,q_t)
\ge \underline{\operatorname{LB}}_\ell(q_t)
\ge U_\ell^{(t)}
\ge D_i^{(t)}.
\]
Equation~\ref{supp:eq:dense} therefore returns $D_i^{(t+1)}=D_i^{(t)}$ for every point. Since no key changes, the exact champion $(U_\ell^{(t)},r_\ell^{(t)})$ also remains unchanged. Conservative rounding can only turn a potentially skippable leaf into a refresh, never an unsafe skip.
\end{proof}

\subsection{Fused exact reduction}
For each leaf, let $z_\ell=(a_\ell,k_\ell)$, where $a_\ell=1$ iff the leaf is refreshed and $k_\ell=(U_\ell,r_\ell)$ is its exact post-update champion. Define
\begin{equation}
(a_1,k_1)\oplus(a_2,k_2)=
\left(a_1+a_2,\max_{\succ_{\mathrm{ref}}}\{k_1,k_2\}\right).
\label{supp:eq:product}
\end{equation}

\begin{lemma}[Tie-breaking equivalence]
Reducing exact leaf champions with $\succ_{\mathrm{ref}}$ returns the same index as reducing all points with the FPS-CUDA comparator.
\end{lemma}
\begin{proof}
Every point is weakly dominated by the exact champion of its leaf. Conversely, the global FPS-CUDA winner belongs to one leaf and, under the same total order, must be that leaf's champion. Hence the two candidate sets have the same maximum, including all distance ties.
\end{proof}

\begin{theorem}[Fused exact-update equivalence]
The fused certificate--refresh--selection pass returns the same active-leaf count and next index as materializing every exact post-update leaf champion and scanning them separately.
\end{theorem}
\begin{proof}
Certificate safety makes retained leaves identical to dense refreshes, while unresolved leaves are refreshed by Eq.~\ref{supp:eq:dense}. Thus every emitted key is the same as in the separated procedure. Integer addition and maximum under a total order are associative, so Eq.~\ref{supp:eq:product} produces the same count and, by tie-breaking equivalence, the same winner.
\end{proof}

\begin{proposition}[Flat-state probe lower bound]
Without an auxiliary winner hierarchy, any exact selector storing one champion per leaf requires $\Omega(L)$ leaf-state probes in the worst iteration.
\end{proposition}
\begin{proof}
Suppose a selector omits one leaf. Construct two states identical on every observed leaf: in one, the omitted leaf is below the observed maximum; in the other, it is the unique maximum. The selector has the same observations and output in both states, so it fails on one. The fused pass meets this lower bound with one traversal in the stated flat-state model.
\end{proof}

\subsection{Witness validity and adaptive equivalence}
Partition the leaves into $S$ shards. Each shard stores an exact champion and its champion leaf, called the witness. Because nearest-sample distances are monotone,
\begin{equation}
D_i^{(t+1)}\le D_i^{(t)}
\quad\Longrightarrow\quad
U_\ell^{(t+1)}\le U_\ell^{(t)}.
\label{supp:eq:monotone}
\end{equation}

\begin{lemma}[Witness validity]
If a shard's witness leaf is unchanged, the stored shard champion remains exact under $\succ_{\mathrm{ref}}$.
\end{lemma}
\begin{proof}
The witness dominated the shard before the update and its complete ordered key is unchanged. Every competing key can only remain fixed or decrease by Eq.~\ref{supp:eq:monotone}; therefore no competitor can overtake it. Unchanged ties retain the same total-order winner.
\end{proof}

If the witness leaf is refreshed, its shard is marked invalid and rebuilt from its exact leaf champions. A full-shard rebuild is also exact. The scale dispatcher selects witness-shard iff $L\ge40000$, $M\ge2048$, and $LM\ge2^{25}$. Otherwise it selects fused-flat.

\begin{theorem}[Adaptive ordered-index equivalence]
Under the certificate contract in Eq.~\ref{supp:eq:fp32-lb-contract} and the same seed, input order, FP32 distance primitive, initializer, and $\succ_{\mathrm{ref}}$ as FPS-CUDA, adaptive CertSkip-FPS returns the identical complete ordered index sequence.
\end{theorem}
\begin{proof}
Induct over FPS iterations. The seed supplies an identical first point. Assume both algorithms have the same selected prefix and exact maintained state before iteration $t$. Certificate safety shows that every skipped leaf is unchanged by a dense update; active and dense-window leaves execute Eq.~\ref{supp:eq:dense}. The fused path exposes the same global winner by fused exact-update equivalence. The hierarchical path retains only valid witnesses, rebuilds every invalid shard exactly, and reduces exact shard champions under the same comparator. Hence either route selects the same next index as FPS-CUDA and establishes the invariant for iteration $t+1$. Induction gives equality of the full ordered sequence. Since routing changes only which exact procedure is used, a suboptimal route can affect runtime but not the result.
\end{proof}

\section{Algorithms and Complexity}

\begin{algorithm}[!t]
\caption{Dense FPS under FPS-CUDA semantics}
\label{supp:alg:dense}
\begin{algorithmic}[1]
\REQUIRE Points $P$, sample count $M$, seed $q_0$
\STATE $Q\gets[q_0]$; set every $D_i$ to FPS-CUDA's matched initial sentinel.
\FOR{$t=0$ to $M-2$}
  \STATE $D_i\gets\min(D_i,\widehat d_{\mathrm{ref}}(p_i,q_t))$ for every $p_i$.
  \STATE $q_{t+1}\gets\max_{\succ_{\mathrm{ref}}}\{(D_i,i)\}$; append it to $Q$.
\ENDFOR
\RETURN $Q$
\end{algorithmic}
\end{algorithm}

\begin{algorithm}[!t]
\caption{Full scale-adaptive CertSkip-FPS}
\label{supp:alg:certskip}
\begin{algorithmic}[1]
\REQUIRE Points $P$, sample count $M$, leaf size $K$, seed $q_0$
\STATE $Q\gets[q_0]$; set every $D_i$ to FPS-CUDA's matched initial sentinel.
\STATE Form Morton leaves and exact leaf champions; choose route $\rho$ from $(L,M)$.
\STATE If $\rho$ is witness, build exact initial shard champions.
\FOR{$t=0$ to $M-2$}
  \STATE Certify or exactly refresh every leaf for newest sample $q_t$.
  \IF{$\rho$ is fused-flat}
    \STATE Reduce $(a_\ell,k_\ell)$ with $\oplus$ to obtain active count and $q_{t+1}$.
  \ELSE
    \STATE Invalidate refreshed witness shards and rebuild them exactly.
    \STATE Reduce exact shard champions to obtain $q_{t+1}$.
  \ENDIF
  \STATE Update the exact dense-window guard; append $q_{t+1}$ to $Q$.
\ENDFOR
\RETURN $Q$ in original-index order.
\end{algorithmic}
\end{algorithm}

Let $A_t$ and $I_t$ be the active-leaf and invalid-shard counts. Dense FPS costs $O(NM)$. Fused-flat costs $O(N+ML+K\sum_tA_t)$, and witness maintenance adds $O(MS+(L/S)\sum_tI_t)$. Both retain the dense worst case. Certified leaves avoid point evaluations, fusion eliminates a second full winner scan, and witness reuse reduces large-scale winner maintenance.

QuickFPS organizes spatial buckets, whereas RadiusFPS uses spherical voxels and coordinate-wise point skipping \cite{han2023quickfps,yu2026radiusfps}. These methods and CertSkip-FPS share conservative geometric pruning ideas. RadiusFPS-G also fuses GPU work. CertSkip-FPS couples the specified FPS-CUDA ordered-index contract with fused certificate--refresh--winner maintenance and invalidation-driven reuse of exact shard champions. The complexity expressions above separate active-point work from winner maintenance: fusion removes a second leaf-champion scan, and witnesses rescan a shard only after invalidation. Spatial pruning does not remove the dense worst case. This comparison concerns algorithmic work and exactness contracts, rather than a cross-system runtime ranking.

\section{Experimental Protocol}

\subsection{Primary tasks, models, and implementation}
S3DIS uses Area~5 with 68 point clouds and ScanNet uses the complete 312-cloud validation set. PointVector-L and PointNeXt-L checkpoints are fixed for every sampler. ShapeNetPart part segmentation and ScanObjectNN classification use PointNeXt-S and test integration rather than the large-cloud speed claim. No model is retrained or fine-tuned. Only the inference-time sampler is replaced.

The frozen configuration uses leaf capacity $K=16$, absolute certificate allowance $10^{-6}$ with the relative guard above, and $S=128$ witness shards. The dense guard uses $(\tau,R,W)=(0.85,2,8)$: two consecutive rounds above 85\% active leaves trigger eight dense rounds. More than 50\% invalid shards triggers a full rebuild. The scale gate remains unchanged. Its work condition is redundant at the frozen thresholds because $40000\cdot2048=81920000>2^{25}$. The minimum-size threshold is zero, so no call is routed to external FPS-CUDA. A hardware- and workload-calibrated dense fallback is a useful deployment extension, while this evaluation exposes the frozen method's own gains and limits.

Primary experiments use an exclusive RTX~4090 with 16 fixed Intel Xeon Gold 6430 CPU cores. Cross-GPU replays use RTX~2080~Ti and NVIDIA A800 80GB PCIe after recompiling the same implementation for SM75 and SM80, respectively. No algorithm parameter is changed. The A800 environment uses Python 3.7.16, PyTorch 1.10.1 with CUDA runtime 11.3, CUDA toolkit 11.8, cuDNN 8.2, and 12 GPU-local CPU cores, with OMP, MKL, OpenBLAS, and NumExpr restricted to one thread. Operator timings use CUDA events, 10 warmup calls, and 20 repeated measurements, with profiler calls separated from timed calls. The archived RTX~4090 FPS-CUDA, ablation, and final-method runs are matched by joint configuration keys, coordinates, and reference-index hashes. They are not presented as one interleaved timing run. The common cross-GPU manifest was frozen before either replay timing and uses a fixed FPS-CUDA-first order, selected by point count, dataset coverage, sampling ratio, route coverage, and existing RTX~4090 anchors, never replay-device timing.

\subsection{Baselines and measurement scopes}
The semantic-segmentation comparison includes FPS-CUDA, Official QuickFPS-GPU, FlashFPS with 25\%, 50\%, and 75\% pruning, and CertSkip-FPS. The QuickFPS adapter was checked against the official standalone implementation on six real clouds from 48K to 3.98M points. FPS-CUDA supplies the ordered-index reference. End-to-end latency accumulates GPU-synchronized \texttt{model(data)} forward time, excluding input preparation, host-to-device transfer, output merging, and metric computation outside that interval. FPS-only CUDA-event timing includes Morton sorting, AABB construction, and sampling with reused workspace, excluding cold allocation. The QuickFPS-GPU adapter's per-call allocation remains inside its measured invocation. Historical formal operator archives contain means rather than per-repeat samples. The parameter scan below uses five warmups and ten repeats, while the formal operator and separate phase studies use ten warmups and twenty repeats.

The separate RTX~4090 ScanNet phase study uses $N=(49914,149996,297865)$ and $M=\lfloor N/4\rfloor$, all on the flat path. Morton sorting accounts for $(0.768,0.189,0.078)\%$ of full operator latency. Initialization including AABBs and champions accounts for $(0.049,0.031,0.021)\%$ of kernel cycles in a separate \texttt{clock64} study. These fractions have different denominators. Uninstrumented CertSkip-FPS means and sample standard deviations over twenty timed calls are $(82.187\pm0.065,394.337\pm0.151,1168.771\pm0.182)$ ms in the same input order. Scripts for repeating these timing measurements will be included in the code release.

\section{Extended Accuracy and End-to-End Results}

\begin{table*}[!t]
\centering
\begin{minipage}{\suppTableLarge}
\centering
{
\footnotesize
\renewcommand{\arraystretch}{0.92}
\setlength{\tabcolsep}{2.6pt}
\begin{tabular*}{\linewidth}{@{\extracolsep{\fill}}llccccc@{}}
\toprule
Backbone & Method & Eq. & OA & mAcc & mIoU & $\Delta$mIoU \\
\midrule
\multirow{6}{*}{PointVector-L} & FPS-CUDA (baseline; NeurIPS'17) & Ref. & 90.97 & 76.75 & 70.83 & 0.00 \\
 & QuickFPS-GPU (TCAD'23) & No & 90.92 & 76.65 & 70.74 & -0.09 \\
 & FlashFPS-25\% (DAC'26) & No & 90.93 & 76.74 & 70.79 & -0.04 \\
 & FlashFPS-50\% (DAC'26) & No & 90.84 & 76.56 & 70.55 & -0.28 \\
 & FlashFPS-75\% (DAC'26) & No & 90.70 & 76.32 & 70.27 & -0.56 \\
 & CertSkip-FPS (ours) & Yes & \textbf{90.97} & \textbf{76.75} & \textbf{70.83} & \textbf{0.00} \\
\midrule
\multirow{6}{*}{PointNeXt-L} & FPS-CUDA (baseline; NeurIPS'17) & Ref. & 90.09 & 75.76 & 69.33 & 0.00 \\
 & QuickFPS-GPU (TCAD'23) & No & 90.08 & 75.76 & 69.30 & -0.03 \\
 & FlashFPS-25\% (DAC'26) & No & 90.05 & 75.70 & 69.21 & -0.12 \\
 & FlashFPS-50\% (DAC'26) & No & 90.00 & 75.60 & 69.13 & -0.20 \\
 & FlashFPS-75\% (DAC'26) & No & 89.92 & 75.48 & 69.01 & -0.32 \\
 & CertSkip-FPS (ours) & Yes & \textbf{90.09} & \textbf{75.76} & \textbf{69.33} & \textbf{0.00} \\
\bottomrule
\end{tabular*}
}
\caption{Complete S3DIS semantic-segmentation accuracy on RTX~4090. ``Eq.'' denotes complete ordered-index equivalence; all metrics are percentage points and $\Delta$mIoU is relative to FPS-CUDA. Bold marks each backbone's best value, with ours highlighted for baseline ties.}
\label{supp:tab:s3dis}
\end{minipage}
\end{table*}

\begin{table*}[!t]
\centering
\begin{minipage}{\suppTableLarge}
\centering
{
\footnotesize
\renewcommand{\arraystretch}{0.92}
\setlength{\tabcolsep}{2.6pt}
\begin{tabular*}{\linewidth}{@{\extracolsep{\fill}}llccccc@{}}
\toprule
Backbone & Method & Eq. & OA & mAcc & mIoU & $\Delta$mIoU \\
\midrule
\multirow{6}{*}{PointVector-L} & FPS-CUDA (baseline; NeurIPS'17) & Ref. & 89.11 & 77.96 & 70.05 & 0.00 \\
 & QuickFPS-GPU (TCAD'23) & No & 89.03 & 77.84 & 69.85 & -0.20 \\
 & FlashFPS-25\% (DAC'26) & No & 89.06 & 77.88 & 69.96 & -0.09 \\
 & FlashFPS-50\% (DAC'26) & No & 88.98 & 77.77 & 69.84 & -0.21 \\
 & FlashFPS-75\% (DAC'26) & No & 88.84 & 77.34 & 69.43 & -0.62 \\
 & CertSkip-FPS (ours) & Yes & \textbf{89.11} & \textbf{77.96} & \textbf{70.05} & \textbf{0.00} \\
\midrule
\multirow{6}{*}{PointNeXt-L} & FPS-CUDA (baseline; NeurIPS'17) & Ref. & 89.03 & 78.54 & 70.33 & 0.00 \\
 & QuickFPS-GPU (TCAD'23) & No & 89.02 & 78.54 & 70.33 & 0.00 \\
 & FlashFPS-25\% (DAC'26) & No & \textbf{89.09} & \textbf{78.58} & \textbf{70.42} & \textbf{+0.09} \\
 & FlashFPS-50\% (DAC'26) & No & 89.00 & 78.44 & 70.27 & -0.06 \\
 & FlashFPS-75\% (DAC'26) & No & 88.85 & 78.19 & 69.94 & -0.39 \\
 & CertSkip-FPS (ours) & Yes & 89.03 & 78.54 & 70.33 & 0.00 \\
\bottomrule
\end{tabular*}
}
\caption{Complete ScanNet semantic-segmentation accuracy on RTX~4090. ``Eq.'' denotes complete ordered-index equivalence; all metrics are percentage points and $\Delta$mIoU is relative to FPS-CUDA. Bold marks each backbone's best value, with ours highlighted for baseline ties.}
\label{supp:tab:scannet}
\end{minipage}
\end{table*}

\begin{table*}[!t]
\centering
\begin{minipage}{\suppTableLarge}
\centering
{
\footnotesize
\setlength{\tabcolsep}{2.6pt}
\begin{tabular*}{\linewidth}{@{\extracolsep{\fill}}lllccc@{}}
\toprule
Dataset & Backbone & Method & Total (s) $\downarrow$ & Avg./cloud (s) $\downarrow$ & Speedup ($\times$) $\uparrow$ \\
\midrule
\multirow{4}{*}{S3DIS} & \multirow{2}{*}{PointVector-L} & FPS-CUDA (baseline) & 2088.526 & 30.714 & 1.00$\times$ \\
 & & CertSkip-FPS (ours) & 1151.637 & 16.936 & 1.81$\times$ \\
 & \multirow{2}{*}{PointNeXt-L} & FPS-CUDA (baseline) & 2076.226 & 30.533 & 1.00$\times$ \\
 & & CertSkip-FPS (ours) & 1140.958 & 16.779 & 1.82$\times$ \\
\midrule
\multirow{4}{*}{ScanNet} & \multirow{2}{*}{PointVector-L} & FPS-CUDA (baseline) & 2821.766 & 9.044 & 1.00$\times$ \\
 & & CertSkip-FPS (ours) & 1394.342 & 4.469 & 2.02$\times$ \\
 & \multirow{2}{*}{PointNeXt-L} & FPS-CUDA (baseline) & 2777.023 & 8.901 & 1.00$\times$ \\
 & & CertSkip-FPS (ours) & 1349.529 & 4.325 & 2.06$\times$ \\
\bottomrule
\end{tabular*}
}
\caption{Complete RTX~4090 application-level end-to-end latency on S3DIS Area~5 (68 clouds) and ScanNet validation (312 clouds). Times are seconds; speedup is relative to FPS-CUDA ($1\times$).}
\label{supp:tab:e2e}
\end{minipage}
\end{table*}

On RTX~4090, S3DIS/PointNeXt-L mean forward latencies are 30.533, 17.262, 17.734, and 16.779 s/cloud for FPS-CUDA, Official QuickFPS-GPU, FlashFPS-25\%, and CertSkip-FPS, respectively.

\noindent
\begin{minipage}{\linewidth}
\centering
{
\scriptsize
\setlength{\tabcolsep}{2.4pt}
\begin{tabular*}{\linewidth}{@{\extracolsep{\fill}}llcc@{}}
\toprule
Task & Method & Main metric & Secondary metric \\
\midrule
\multirow{2}{*}{ShapeNetPart} & FPS-CUDA (baseline) & I-mIoU 86.73 & C-mIoU 84.23 \\
 & CertSkip-FPS (ours) & I-mIoU 86.73 & C-mIoU 84.23 \\
\midrule
\multirow{2}{*}{ScanObjectNN} & FPS-CUDA (baseline) & OA 88.17 & mAcc 86.79 \\
 & CertSkip-FPS (ours) & OA 88.17 & mAcc 86.79 \\
\bottomrule
\end{tabular*}
}
\captionof{table}{Cross-task integration with fixed PointNeXt-S checkpoints. I/C-mIoU denote instance/class mIoU; FPS-CUDA is the baseline and CertSkip-FPS is ours. The 1K--2K-point tests report task integration and metric preservation.}
\label{supp:tab:transfer}
\end{minipage}
\par

\begin{table*}[!t]
\centering
\begin{minipage}{\suppTableMedium}
\centering
{
\scriptsize
\renewcommand{\arraystretch}{0.92}
\setlength{\tabcolsep}{1.7pt}
\begin{tabular*}{\linewidth}{@{\extracolsep{\fill}}lcccccc@{}}
\toprule
Dataset & Ratio & Mean $N$ & FPS-CUDA (ms) & CertSkip-FPS (ms) & Speedup ($\times$) $\uparrow$ & Exact \\
\midrule
\multirow{3}{*}{S3DIS} & $N/4$ & \multirow{3}{*}{1,000,390} & 79,943.07 & 15,605.24 & \textbf{5.12$\times$} & 100\% \\
 & $N/8$ & & 39,976.15 & 7,737.29 & \textbf{5.17$\times$} & 100\% \\
 & $N/16$ & & 19,984.17 & 3,849.07 & \textbf{5.19$\times$} & 100\% \\
\midrule
\multirow{3}{*}{ScanNet} & $N/4$ & \multirow{3}{*}{158,590} & 1,333.53 & 455.26 & \textbf{2.93$\times$} & 100\% \\
 & $N/8$ & & 666.33 & 229.78 & \textbf{2.90$\times$} & 100\% \\
 & $N/16$ & & 333.73 & 116.84 & \textbf{2.86$\times$} & 100\% \\
\bottomrule
\end{tabular*}
}
\caption{Per-ratio FPS-operator latency on RTX~4090 for 20 clouds per dataset (120 configurations). Speedup is relative to FPS-CUDA ($1\times$); ``Exact'' denotes complete ordered-index equivalence, and bold marks speedup results.}
\label{supp:tab:operator-ratio}
\end{minipage}
\par\medskip
\begin{minipage}{\suppTableMedium}
\centering
{
\scriptsize
\renewcommand{\arraystretch}{0.90}
\setlength{\tabcolsep}{2.0pt}
\begin{tabular*}{\linewidth}{@{\extracolsep{\fill}}lcccccc@{}}
\toprule
Dataset &
\shortstack{FPS-CUDA\\(s) $\downarrow$} &
\shortstack{Basic\\(s) $\downarrow$} &
\shortstack{Fused-flat\\(s) $\downarrow$} &
\shortstack{Full\\(s) $\downarrow$} &
\shortstack{Full over FPS-CUDA\\($\times$) $\uparrow$} &
\shortstack{Full over Fused-flat\\($\times$) $\uparrow$} \\
\midrule
S3DIS & 2798.068 & 664.010 & 605.946 & \textbf{543.832} & 5.145$\times$ & 1.114$\times$ \\
ScanNet & 46.672 & 22.153 & 16.040 & \textbf{16.038} & 2.910$\times$ & 1.000$\times$ \\
\midrule
Overall & 2844.740 & 686.164 & 621.986 & \textbf{559.870} & 5.081$\times$ & 1.111$\times$ \\
\bottomrule
\end{tabular*}
}
\caption{Component ablation on the same 120 hash-matched configurations. Basic separates certified update and winner scans, Fused-flat fuses them, and Full is CertSkip-FPS. Speedups compare Full with the named $1\times$ reference; bold marks the lowest runtime.}
\label{supp:tab:ablation}
\end{minipage}
\par\medskip
\begin{minipage}{\suppTableMedium}
\centering
{
\scriptsize
\renewcommand{\arraystretch}{0.88}
\setlength{\tabcolsep}{2.0pt}
\begin{tabular*}{\linewidth}{@{\extracolsep{\fill}}lcccccc@{}}
\toprule
Group & Configs &
\shortstack{RTX~4090\\speedup ($\times$) $\uparrow$} &
\shortstack{RTX~2080~Ti\\speedup ($\times$) $\uparrow$} &
\shortstack{A800\\speedup ($\times$) $\uparrow$} &
\shortstack{A800/RTX~4090\\speedup ratio} &
\shortstack{A800/RTX~2080~Ti\\speedup ratio} \\
\midrule
Overall & 48 & 4.976813$\times$ & 5.559538$\times$ & 6.323560$\times$ & 1.270604 & 1.137426 \\
S3DIS & 24 & 5.045741$\times$ & 5.636975$\times$ & 6.450324$\times$ & 1.278370 & 1.144288 \\
ScanNet & 24 & 2.987792$\times$ & 3.309501$\times$ & 2.389019$\times$ & 0.799593 & 0.721867 \\
Flat & 33 & 3.429863$\times$ & 3.684721$\times$ & 2.711389$\times$ & 0.790524 & 0.735846 \\
Witness & 15 & 5.145088$\times$ & 5.770404$\times$ & 6.688196$\times$ & 1.299919 & 1.159052 \\
$N/4$ & 16 & 4.956643$\times$ & 5.554590$\times$ & 6.266410$\times$ & 1.264245 & 1.128150 \\
$N/8$ & 16 & 4.997617$\times$ & 5.563744$\times$ & 6.393167$\times$ & 1.279243 & 1.149076 \\
$N/16$ & 16 & 5.016732$\times$ & 5.570974$\times$ & 6.415127$\times$ & 1.278746 & 1.151527 \\
\bottomrule
\end{tabular*}
}
\caption{Aggregate operator portability over 48 matched configurations. GPU columns report weighted speedup over same-device FPS-CUDA ($1\times$); the last two columns compare speedup magnitudes, not raw latency.}
\label{supp:tab:crossgpu-groups}
\end{minipage}
\end{table*}

ShapeNetPart uses 2048 input points. ScanObjectNN uses 1024 points with seed 42, deterministic CuDNN, and zero dataloader workers. These tests demonstrate fixed-checkpoint integration and preservation of the reported task metrics.

\section{Extended RTX 4090 Operator Results}

The parameter scan varies $K=8/16/32$ on the flat path and $S=64/128/256$ on the witness path. All 36 configurations reproduce the reference indices. Each family holds six inputs and the execution path fixed. Summed flat times relative to $K=16$ are $1.922/1.000/0.568$, while summed witness times relative to $S=128$ are $1.072/1.000/0.964$. These measurements expose the trade-off between leaf refresh work and metadata or shard maintenance. The main experiments keep the same frozen parameters rather than tuning each input. Scripts and configurations for rerunning this parameter sweep will be included in the code release.

Summing the $N/4,N/8,N/16$ times at approximately $0.640/0.800/0.973/1.267/2.865$ million points gives Full-over-Fused-flat gains of $1.027/1.046/1.065/1.089/1.140\times$. The 99.985\% skip ratio counts omitted leaf refreshes, not omitted total work. For the 2,865,301-point S3DIS cloud at $M=716325$, FPS-CUDA takes 369.935 s and CertSkip-FPS takes 68.150 s. The latter still performs approximately $1.283\times10^{11}$ certificate checks and $9.169\times10^7$ shard-champion visits, in addition to refreshing, rebuilding, reduction, and synchronization. Operation counts are not wall-time fractions.

Across the 120 configurations, the minimum, median, and maximum individual FPS-CUDA/CertSkip-FPS time ratios are $1.424\times$, $3.257\times$, and $5.651\times$. This cross-configuration distribution complements the summed-time speedup and the separate repeated-call variability study. Evaluation scripts and configuration details for this 120-configuration benchmark will be included in the code release.

The weighted 5.081$\times$ overall speedup is a ratio of summed times, not the arithmetic mean of 120 per-configuration ratios. The profiler records a 99.985\% overall skip ratio. On the strongest measured configuration, a 3,979,386-point S3DIS cloud at $M=N/16$, CertSkip-FPS reaches 5.65$\times$ and returns the complete FPS-CUDA sequence.

\section{Cross-GPU Portability}

\subsection{Matched design and aggregate results}
The frozen final CertSkip-FPS implementation is replayed directly on RTX~2080~Ti and NVIDIA A800 without device-specific parameter tuning. The matched operator subset contains eight S3DIS and eight ScanNet clouds at $M=N/4,N/8,N/16$, for 48 configurations: 33 fused-flat and 15 witness. Selection is frozen before either replay and does not inspect its measurements. Coordinate hashes, sampling ratios, predicted and observed routes, and complete output-index hashes are checked against the RTX~4090 archive.

All 48 configurations accelerate on each GPU and reproduce the same complete ordered sequences. Per-configuration median speedups are 3.341084$\times$, 3.594990$\times$, and 2.659571$\times$ on RTX~4090, RTX~2080~Ti, and A800, respectively. The A800 minimum is 1.216849$\times$ and its mean is 3.017140$\times$. Its 6.323560$\times$ weighted result gives substantial weight to the largest S3DIS cloud, which accounts for 76.43\% of accumulated A800 FPS-CUDA time. Removing that cloud's three ratios still yields 3.716986$\times$ on A800, compared with 4.303621$\times$ on RTX~4090 and 4.734179$\times$ on RTX~2080~Ti. Only 6/48 A800 per-configuration speedups exceed their RTX~4090 counterparts and 3/48 exceed RTX~2080~Ti, demonstrating consistently positive but architecture-dependent gains rather than uniform speedup retention.

\newpage
\subsection{PointNeXt-L end-to-end replay}

\begin{center}
\begin{minipage}{\linewidth}
\centering
{
\scriptsize
\renewcommand{\arraystretch}{0.90}
\setlength{\tabcolsep}{2.0pt}
\begin{tabular*}{\linewidth}{@{\extracolsep{\fill}}llccc@{}}
\toprule
Dataset & GPU & \shortstack{FPS-CUDA\\(s) $\downarrow$} & \shortstack{CertSkip-FPS\\(s) $\downarrow$} & \shortstack{Speedup\\($\times$) $\uparrow$} \\
\midrule
\multirow{3}{*}{S3DIS} & RTX~4090 & 2076.226 & 1140.958 & 1.819722$\times$ \\
 & RTX~2080~Ti & 3352.964 & 1720.483 & 1.948850$\times$ \\
 & A800 & 2662.364 & 1694.608 & 1.571080$\times$ \\
\midrule
\multirow{3}{*}{ScanNet} & RTX~4090 & 2777.023 & 1349.529 & 2.057772$\times$ \\
 & RTX~2080~Ti & 4472.333 & 2051.295 & 2.180249$\times$ \\
 & A800 & 3514.610 & 1981.737 & 1.773500$\times$ \\
\midrule
\multirow{3}{*}{Overall} & RTX~4090 & 4853.249 & 2490.487 & 1.948715$\times$ \\
 & RTX~2080~Ti & 7825.297 & 3771.778 & 2.074697$\times$ \\
 & A800 & 6176.974 & 3676.345 & 1.680194$\times$ \\
\bottomrule
\end{tabular*}
}
\captionof{table}{Cross-GPU PointNeXt-L E2E latency on complete S3DIS/ScanNet splits (68/312 clouds). Times are seconds; speedup is over same-device FPS-CUDA ($1\times$).}
\label{supp:tab:crossgpu-e2e}
\end{minipage}
\end{center}

On both replay GPUs, FPS-CUDA and CertSkip-FPS obtain identical two-decimal task metrics: S3DIS OA/mAcc/mIoU is 90.09/75.76/69.33 for both methods, and ScanNet is 89.04/78.57/70.40. On A800, the two complete splits reduce cumulative time by 36.35\% and 43.61\%, or 40.48\% overall. These E2E replays report application latency and task metrics using historical per-method seeds. S3DIS retains the 68-cloud order. ScanNet evaluates the same complete 312-cloud set, with 33/312 enumeration positions matching the historical RTX~4090 run. The 48-configuration operator suite provides strictly paired cross-GPU ordered-index comparisons.

\subsection{Complete matched operator rows}
Tables~\ref{supp:tab:crossgpu-s3dis} and~\ref{supp:tab:crossgpu-scannet} report every matched configuration. ``RTX2080 FPS/ours'' are mean operator milliseconds after warmup. The three speedup columns are each relative to FPS-CUDA on the corresponding device. Every row matches local FPS-CUDA and the cross-GPU coordinate, route, and complete output-index hashes.

\begin{table*}[p]
\centering
\begin{minipage}{\suppTableLarge}
\centering
{
\scriptsize
\setlength{\tabcolsep}{1.8pt}
\begin{tabular*}{\linewidth}{@{\extracolsep{\fill}}lcccccccc@{}}
\toprule
Cloud & $N$ & Ratio & Route & \multicolumn{2}{c}{RTX~2080~Ti latency (ms)} & RTX~2080~Ti & RTX~4090 & A800 \\
\cmidrule(lr){5-6}
 & & & & FPS-CUDA & CertSkip-FPS & Speedup ($\times$) $\uparrow$ & Speedup ($\times$) $\uparrow$ & Speedup ($\times$) $\uparrow$ \\
\midrule
A2-hallway-6 & 267723 & $N/4$ & Flat & 5072.681 & 1526.688 & 3.322671 & 3.006801 & 2.343799 \\
A2-hallway-6 & 267723 & $N/8$ & Flat & 2536.301 & 733.400 & 3.458279 & 3.146666 & 2.479840 \\
A2-hallway-6 & 267723 & $N/16$ & Flat & 1268.067 & 358.745 & 3.534726 & 3.236304 & 2.572985 \\
A6-pantry-1 & 496232 & $N/4$ & Flat & 17505.366 & 4561.302 & 3.837801 & 3.636851 & 2.839550 \\
A6-pantry-1 & 496232 & $N/8$ & Flat & 8751.645 & 2229.666 & 3.925092 & 3.761170 & 2.964745 \\
A6-pantry-1 & 496232 & $N/16$ & Flat & 4375.502 & 1097.420 & 3.987083 & 3.857272 & 3.064219 \\
A6-office-31 & 526365 & $N/4$ & Flat & 19714.764 & 4982.751 & 3.956602 & 3.744942 & 2.942883 \\
A6-office-31 & 526365 & $N/8$ & Flat & 9858.816 & 2437.634 & 4.044421 & 3.866883 & 3.063672 \\
A6-office-31 & 526365 & $N/16$ & Flat & 4926.848 & 1202.531 & 4.097067 & 3.955072 & 3.155824 \\
A5-WC-2 & 640250 & $N/4$ & Witness & 29174.491 & 6725.504 & 4.337889 & 3.985148 & 2.946974 \\
A5-WC-2 & 640250 & $N/8$ & Witness & 14671.086 & 3339.141 & 4.393671 & 4.041004 & 2.998649 \\
A5-WC-2 & 640250 & $N/16$ & Witness & 7334.080 & 1663.800 & 4.408031 & 4.084013 & 3.041583 \\
A3-office-5 & 800364 & $N/4$ & Witness & 45632.688 & 9586.008 & 4.760343 & 4.306347 & 3.184305 \\
A3-office-5 & 800364 & $N/8$ & Witness & 22835.145 & 4757.992 & 4.799324 & 4.357261 & 3.231316 \\
A3-office-5 & 800364 & $N/16$ & Witness & 11417.941 & 2373.474 & 4.810644 & 4.393779 & 3.266585 \\
A4-office-21 & 973020 & $N/4$ & Witness & 67220.244 & 13272.897 & 5.064474 & 4.567178 & 3.362702 \\
A4-office-21 & 973020 & $N/8$ & Witness & 33619.072 & 6598.135 & 5.095238 & 4.617243 & 3.405819 \\
A4-office-21 & 973020 & $N/16$ & Witness & 16804.750 & 3293.816 & 5.101909 & 4.651570 & 3.435504 \\
A3-confRoom-1 & 1266990 & $N/4$ & Witness & 113760.775 & 20995.969 & 5.418220 & 4.835469 & 5.000472 \\
A3-confRoom-1 & 1266990 & $N/8$ & Witness & 56884.175 & 10443.443 & 5.446879 & 4.879135 & 5.179364 \\
A3-confRoom-1 & 1266990 & $N/16$ & Witness & 28446.878 & 5218.084 & 5.451595 & 4.910048 & 5.212796 \\
A5-hallway-5 & 2865301 & $N/4$ & Witness & 580274.000 & 94360.325 & 6.149555 & 5.428267 & 8.017049 \\
A5-hallway-5 & 2865301 & $N/8$ & Witness & 289900.825 & 47277.281 & 6.131927 & 5.455922 & 8.139813 \\
A5-hallway-5 & 2865301 & $N/16$ & Witness & 144900.125 & 23607.816 & 6.137803 & 5.460881 & 8.131149 \\
\bottomrule
\end{tabular*}
}
\caption{All 24 matched S3DIS operator configurations. RTX~2080~Ti values are post-warmup milliseconds; GPU speedups are relative to same-device FPS-CUDA ($1\times$). Route is the selected exact path, and all rows reproduce the reference sequence.}
\label{supp:tab:crossgpu-s3dis}
\end{minipage}
\par\medskip
\begin{minipage}{\suppTableLarge}
\centering
{
\scriptsize
\setlength{\tabcolsep}{1.8pt}
\begin{tabular*}{\linewidth}{@{\extracolsep{\fill}}lcccccccc@{}}
\toprule
Cloud & $N$ & Ratio & Route & \multicolumn{2}{c}{RTX~2080~Ti latency (ms)} & RTX~2080~Ti & RTX~4090 & A800 \\
\cmidrule(lr){5-6}
 & & & & FPS-CUDA & CertSkip-FPS & Speedup ($\times$) $\uparrow$ & Speedup ($\times$) $\uparrow$ & Speedup ($\times$) $\uparrow$ \\
\midrule
scene0663\_02 & 48076 & $N/4$ & Flat & 179.669 & 110.099 & 1.631880 & 1.521794 & 1.286571 \\
scene0663\_02 & 48076 & $N/8$ & Flat & 89.818 & 55.993 & 1.604081 & 1.472077 & 1.260692 \\
scene0663\_02 & 48076 & $N/16$ & Flat & 44.903 & 28.863 & 1.555697 & 1.423633 & 1.216849 \\
scene0328\_00 & 111467 & $N/4$ & Flat & 903.465 & 344.724 & 2.620839 & 2.325017 & 1.866320 \\
scene0328\_00 & 111467 & $N/8$ & Flat & 451.658 & 174.567 & 2.587312 & 2.294740 & 1.847623 \\
scene0328\_00 & 111467 & $N/16$ & Flat & 225.794 & 89.319 & 2.527940 & 2.255898 & 1.813938 \\
scene0430\_01 & 126166 & $N/4$ & Flat & 1154.427 & 408.710 & 2.824564 & 2.478919 & 2.007554 \\
scene0430\_01 & 126166 & $N/8$ & Flat & 577.289 & 206.475 & 2.795919 & 2.473339 & 1.993058 \\
scene0430\_01 & 126166 & $N/16$ & Flat & 288.601 & 105.467 & 2.736424 & 2.431063 & 1.960051 \\
scene0685\_01 & 138130 & $N/4$ & Flat & 1376.673 & 467.626 & 2.943964 & 2.611257 & 2.085091 \\
scene0685\_01 & 138130 & $N/8$ & Flat & 688.260 & 236.702 & 2.907710 & 2.574944 & 2.065861 \\
scene0685\_01 & 138130 & $N/16$ & Flat & 344.102 & 120.858 & 2.847171 & 2.544540 & 2.030898 \\
scene0149\_00 & 162396 & $N/4$ & Flat & 1893.557 & 602.661 & 3.141992 & 2.796059 & 2.234948 \\
scene0149\_00 & 162396 & $N/8$ & Flat & 946.835 & 304.950 & 3.104887 & 2.758566 & 2.217148 \\
scene0149\_00 & 162396 & $N/16$ & Flat & 473.307 & 155.838 & 3.037166 & 2.716729 & 2.179304 \\
scene0647\_01 & 194360 & $N/4$ & Flat & 2707.169 & 796.175 & 3.400221 & 3.028976 & 2.419451 \\
scene0647\_01 & 194360 & $N/8$ & Flat & 1353.539 & 402.041 & 3.366666 & 3.003823 & 2.403642 \\
scene0647\_01 & 194360 & $N/16$ & Flat & 676.640 & 204.807 & 3.303785 & 2.957657 & 2.369817 \\
scene0389\_00 & 201003 & $N/4$ & Flat & 2890.322 & 841.746 & 3.433721 & 3.048028 & 2.440943 \\
scene0389\_00 & 201003 & $N/8$ & Flat & 1445.411 & 425.874 & 3.393985 & 3.025042 & 2.418611 \\
scene0389\_00 & 201003 & $N/16$ & Flat & 722.564 & 217.321 & 3.324869 & 2.974561 & 2.380111 \\
scene0696\_02 & 305916 & $N/4$ & Flat & 6639.921 & 1742.888 & 3.809724 & 3.528250 & 2.808991 \\
scene0696\_02 & 305916 & $N/8$ & Flat & 3320.091 & 885.440 & 3.749652 & 3.498435 & 2.787511 \\
scene0696\_02 & 305916 & $N/16$ & Flat & 1659.722 & 454.065 & 3.655254 & 3.445865 & 2.746157 \\
\bottomrule
\end{tabular*}
}
\caption{All 24 matched ScanNet operator configurations; cloud labels are public scene identifiers. RTX~2080~Ti values are post-warmup milliseconds; GPU speedups are relative to same-device FPS-CUDA ($1\times$). Route is the selected exact path, and all rows reproduce the reference sequence.}
\label{supp:tab:crossgpu-scannet}
\end{minipage}
\end{table*}

\clearpage

\section{Routing and Ordered-Index Stress Tests}

\begin{center}
\begin{minipage}{\linewidth}
\centering
{
\scriptsize
\renewcommand{\arraystretch}{0.90}
\setlength{\tabcolsep}{3.0pt}
\begin{tabular*}{\linewidth}{@{\extracolsep{\fill}}lccccc@{}}
\toprule
Split & F/W & Wins & Gain ($\times$) $\uparrow$ & Gap $\downarrow$ & Exact $\uparrow$ \\
\midrule
S3DIS & 12/24 & 32/36 & 1.1286$\times$ & 0.0323\% & 36/36 \\
ScanNet & 36/0 & 36/36 & 1.1605$\times$ & 0.0000\% & 36/36 \\
\midrule
Overall & 48/24 & 68/72 & 1.1293$\times$ & 0.0315\% & 72/72 \\
\bottomrule
\end{tabular*}
}
\captionof{table}{Held-out scale-only routing (72 cases). F/W counts route selections; Gain is opposite/selected ($1\times$), Gap is to the faster exact route, and Exact counts ordered-index matches.}
\label{supp:tab:routing}
\end{minipage}
\end{center}

The oracle gap is an observed difference between paired path timings on this held-out suite.

The regular stress grid uses
\[
\begin{aligned}
N\in\{&15,16,17,31,32,33,255,256,257,\\
      &1023,1024,1025,4096\},
\end{aligned}
\]
batch sizes 1, 2, and 4; target ratios $N/4$ and $N/16$; forced-flat, forced-witness, and adaptive routing; and random, tie, all-equal, duplicate, collinear, grid, symmetric, small-scale, and large-scale inputs. Complete ordered sequences match in 2106/2106 cases on each of the three evaluated GPUs: 702/702 per batch size, 702/702 per routing mode, and 234/234 per input family. Two additional $N=640000$, $M=2500$ random and tie-heavy adaptive cases enter witness mode and match 2/2 on each GPU. No first mismatch is observed. NaN and infinity are not included.

\section{Workspace Measurements}

All memory quantities in this section are reported in mebibytes (MiB), where $1\,\mathrm{MiB}=2^{20}$ bytes. We compute the peak-allocation delta as $\Delta B=(B_{\mathrm{peak}}-B_{\mathrm{pre}})/2^{20}$ using PyTorch allocation counters.

\begin{center}
\begin{minipage}{\linewidth}
\centering
{
\scriptsize
\renewcommand{\arraystretch}{0.90}
\setlength{\tabcolsep}{1.4pt}
\begin{tabular*}{\linewidth}{@{\extracolsep{\fill}}ccccccc@{}}
\toprule
$N$ & Route & \shortstack{FPS-\\CUDA} & Basic & \shortstack{CertSkip-\\FPS} & \shortstack{Speedup\\($\times$) $\uparrow$} & \shortstack{Peak allocation delta\\(MiB), F/A} \\
\midrule
50000 & Flat & 43.402 & 51.729 & 23.741 & 1.8282$\times$ & 0.199/4.226 \\
100000 & Flat & 60.335 & 44.938 & 31.991 & 1.8860$\times$ & 0.390/9.159 \\
300000 & Flat & 173.307 & 78.318 & 63.501 & 2.7292$\times$ & 1.152/25.836 \\
640000 & Witness & 370.616 & 140.463 & 117.841 & 3.1451$\times$ & 2.449/54.412 \\
1000000 & Witness & 573.622 & 203.320 & 166.827 & 3.4384$\times$ & 3.823/84.666 \\
4000000 & Witness & 2279.294 & 860.234 & 567.606 & 4.0156$\times$ & 16.008/337.538 \\
\bottomrule
\end{tabular*}
}
\captionof{table}{RTX~2080~Ti isolated cold calls at $M=N/16$ (cap 2048). Times are milliseconds; speedup is over FPS-CUDA ($1\times$), and peak delta (MiB) is FPS-CUDA/CertSkip-FPS. Caching is disabled; this is not end-to-end peak memory.}
\label{supp:tab:memory}
\end{minipage}
\end{center}

\newpage
The underlying four-method audit contains 24 method--size calls and 18 exact non-reference calls, with the fused-flat column omitted for width. Measurements report PyTorch peak-allocation deltas from the pre-call baseline for isolated cold calls with workspace caching disabled and $M$ capped at 2048. They complement the uncapped operator benchmark and complete-model memory measurements. At four million points, the final method has a 337.538 MiB allocation delta versus 16.008 MiB for FPS-CUDA, reflecting its additional linear workspace cost. The A800 audit completes all 24 calls without OOM and reports corresponding adaptive/FPS-CUDA allocation deltas of 337.168/16.008 MiB, showing the same workspace overhead.

\begin{center}
\begin{minipage}{\linewidth}
\centering
{
\scriptsize
\renewcommand{\arraystretch}{0.92}
\setlength{\tabcolsep}{2.2pt}
\begin{tabular*}{\linewidth}{@{\extracolsep{\fill}}clccc@{}}
\toprule
Repeat & Method &
\shortstack{Peak allocated\\(MiB)} &
\shortstack{Peak reserved\\(MiB)} &
\shortstack{PID NVML peak\\(MiB)} \\
\midrule
r1 & FPS-CUDA & 4328.690 & 7236.000 & 8550.000 \\
r1 & CertSkip-FPS & 4329.580 & 7266.000 & 8580.000 \\
r2 & CertSkip-FPS & 4329.580 & 7266.000 & 8580.000 \\
r2 & FPS-CUDA & 4328.679 & 7236.000 & 8550.000 \\
\midrule
\multicolumn{2}{l}{Difference of per-method maxima} &
\shortstack{$+0.890$\\(0.021\%)} &
\shortstack{$+30.000$\\(0.415\%)} &
\shortstack{$+30.000$\\(0.351\%)} \\
\bottomrule
\end{tabular*}
}
\captionof{table}{RTX~2080~Ti end-to-end peak memory for PointNeXt-L on the full S3DIS Area~5 split. Values are absolute peaks in MiB; the last row is the difference between the per-method maxima.}
\label{supp:tab:e2e-memory}
\end{minipage}
\end{center}

Each method is evaluated twice in an independent process, with the method order reversed in r2. All 68 scenes and the complete data-transfer, forward, post-processing, and metric paths are covered. PyTorch reports the allocated and reserved peaks, PID-level NVML is sampled every 20 ms, and workspace caching remains enabled. All four runs produce identical OA/mAcc/mIoU of 90.09/75.76/69.33. The 8580 MiB CertSkip-FPS process peak leaves 2684 MiB (23.83\%) of the 11264 MiB device free. These values are complete-model global high-water marks rather than standalone FPS workspace sizes.

\clearpage
\endgroup
\end{document}